\documentclass[11pt]{article}

\usepackage[preprint]{acl}
\usepackage{times}
\usepackage{latexsym}

\usepackage{amsmath}
\usepackage{amssymb} 
\usepackage{booktabs}
\usepackage{array}
\usepackage{enumitem}
\usepackage{algorithm}
\usepackage{algorithmic}

\newcommand{\Ev}{\mathrm{Ev}}
\newcommand{\sess}{\mathrm{sess}}

\usepackage[T1]{fontenc}
\usepackage[utf8]{inputenc}

\usepackage{microtype}

\usepackage{inconsolata}

\usepackage{graphicx}

\title{MemRetain: Combating Silent Forgetting in Long-Term Memory Construction via Variance-Prioritized Retention Replay}

\author{Leikun Liang\textsuperscript{*} \quad Guoshuai Wang\textsuperscript{*} \quad Yushan Han \\
  \bfseries Xingsheng He\textsuperscript{$\dagger$} \quad Qifang Zhao \quad Xiaoxiao Xu \quad Lin Qu \\
  Alibaba Group \\
  \texttt{\{liangleikun.llk,guoshui.wgs,hanyushan.hys,xingsheng.hxs\}@alibaba-inc.com} \\
  \texttt{\{james.zqf,xiaoxiao.xuxx\}@alibaba-inc.com, xide.ql@taobao.com} \\
  \normalsize \textsuperscript{*}\,Equal contribution.\quad \textsuperscript{$\dagger$}\,Corresponding author.}

\begin{document}
\maketitle
\begin{abstract}
Reinforcement learning (RL) has become an increasingly common paradigm for training LLM memory builders that compress multi-session dialogues into external memory. Yet existing rewards leave retention under-supervised: terminal rewards re-test old facts only once at the end, while dense session-level rewards certify only that newly written content is answerable now. Later memory maintenance can therefore render previously answerable questions unanswerable without these rewards noticing---a failure mode we formalize as silent forgetting and measure with a longitudinal protocol separating never-acquired, stably retained, and silently forgotten outcomes, plus the normalized Memory Retention Length (nMRL). We propose MemRetain, which replays historical questions against the current memory as a retention reward. Uniform replay already reduces forgetting, yet a training-side diagnosis shows that it squanders most of its budget: ${\sim}75\%$ of replay groups score identically across rollouts and carry no retention signal. Variance-Prioritized Replay (VPR) therefore allocates the budget to questions whose cross-rollout answer variance predicts informative GRPO gradients. On LoCoMo, LongMemEval, and PerLTQA, MemRetain reduces the silent-forgetting (SilF) rate by 1.69, 1.33, and 0.61 points over the MemBuilder baseline (RL without replay), while improving end-of-dialogue accuracy and nMRL on all three.
\end{abstract}

\section{Introduction}
\begin{figure*}[t]
\centering
\includegraphics[width=\linewidth]{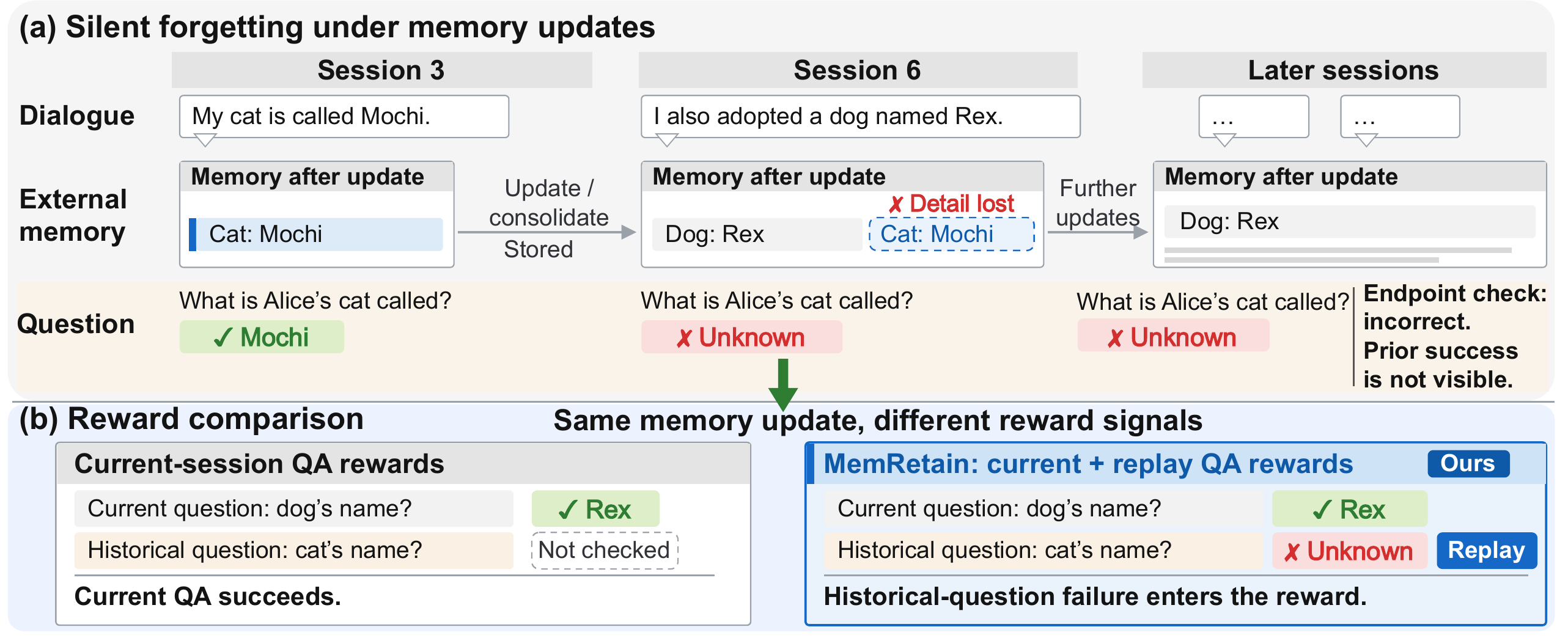}
\caption{Silent forgetting (schematic). (a) A session-6 merge drops the cat's name stored at session 3; an endpoint check sees only the final wrong answer. (b) Same update: current-session QA passes, but MemRetain's replay penalizes the loss.}
\label{fig:idea}
\end{figure*}

LLM-based agents increasingly rely on external memory to maintain coherence and personalization over long-horizon interactions \citep{packer2023memgpt,chhikara2025mem0,wang2025mirix}. A memory builder compresses each dialogue session into structured entries such as user profiles and timestamped events, which downstream agents retrieve to support future interactions. Supervised fine-tuning alone is not enough: labeling every operation is impractical, and imitation does not optimize whether the memory serves downstream questions. Recent work therefore trains memory builders with reinforcement learning from question-answering outcomes: Memory-R1 \citep{yan2026memory} learns memory operations from trajectory-level outcomes, MemBuilder \citep{shen2026membuilder} densifies the signal with session-level synthetic QA and attribution-aware weighting, and CMI-Mem \citep{wang2026cmi} adds an intrinsic information-gain reward for content beyond sampled questions.

These methods differ along two axes, reward density and temporal coverage, and no existing method combines dense per-step feedback with budgeted, selective re-testing of previously stored facts over the full history. (1)~\textbf{Sparse feedback, terminal-only:} trajectory-level rewards re-test old facts only once at the dialogue end, so a retention failure can neither be attributed to the update that caused it nor corrected per step. (2)~\textbf{Dense feedback, present-only or window-bounded:} session-level QA and information-gain rewards give per-step credit but certify only that questions about the new content are answerable \emph{now}, not that earlier ones \emph{remain} answerable; the probe-based Hy-Memory \citep{fei2026hymemory} tests each fact only once, at its window end. (3)~\textbf{Full replay, unaffordable:} re-testing all historical questions at every step would close the gap, but every new session adds more old questions to re-test, so the per-step judging cost keeps growing. The missing supervision matters because stored facts are not safe: later merges, store growth, and the fixed retrieval window can all drop them. We formalize this failure mode for RL-trained memory construction as \textbf{silent forgetting}: previously answerable questions become unanswerable as a side effect of subsequent memory maintenance, invisible to existing write-time rewards. Figure~\ref{fig:idea}(a) shows one such case. The term recently appeared in stateful evaluation \citep{tian2026stage}; we add a longitudinal measurement and a training objective that targets it. End-of-dialogue accuracy also conflates it with a distinct failure: information never successfully stored in the first place.

Silent forgetting is not a hypothetical concern. Under our longitudinal protocol (\S\ref{sec:metrics}), the reproduced MemBuilder baseline loses 5.14\% of questions to silent forgetting on LoCoMo and 2.65\% on LongMemEval (\S\ref{sec:results}); its session-level reward never re-tests those questions once their evidence session has passed, so these losses draw no penalty.

A second, training-side observation motivates our design: under uniform sampling, ${\sim}75\%$ of replay groups receive identical historical scores across rollouts, adding a constant to every rollout's reward and no differential signal to the group-normalized advantage \citep{shao2024deepseekmath}, though current-session variance may still train the group. This fraction persists throughout training (Figure~\ref{fig:retention-dynamics}(d)). Uniform replay therefore squanders most of its budget on signal-dead questions.

We address both gaps. First, a longitudinal protocol scores every question over its full window after its evidence completes, under a fixed retrieval--answering--judging pipeline. A prefix-conjunction statistic decomposes outcomes into \emph{Never} (never acquired), \emph{Stable} (always answerable), and \emph{SilF} (answerable, then lost). The normalized Memory Retention Length (nMRL) is the exposure-weighted fraction of the question--time grid spent in unbroken retention. Second, \textbf{MemRetain} adds a \emph{retention replay} term: each session re-asks a few historical questions against the new memory state, so an update that passes current-session QA can still be penalized (Figure~\ref{fig:idea}(b)). \textbf{Variance-Prioritized Replay} (VPR) spends the limited budget on questions whose cross-rollout answer variance predicts informative gradients, estimated under prefix causality (only sessions up to the current one) from existing judge scores. Together, the retention reward and VPR selection implement variance-prioritized retention replay.

Our contributions are threefold:
\begin{itemize}[nosep]
    \item We formalize silent forgetting and propose a longitudinal protocol with a Never / Stable / SilF decomposition and exposure-weighted nMRL on native questions with fixed denominators.
    \item We propose MemRetain: a retention replay reward that penalizes updates breaking previously answerable questions, plus variance-prioritized selection (VPR) that spends the budget on informative questions.
    \item Experiments on LoCoMo, LongMemEval, and PerLTQA show that MemRetain reduces SilF by 1.69, 1.33, and 0.61 points over the MemBuilder baseline (RL without replay) while improving end-of-dialogue accuracy (Acc@T) and nMRL; ablations isolate replay and variance-guided selection.
\end{itemize}

\section{Related Work}
\paragraph{LLM memory systems and benchmarks.}
Prompting-based frameworks such as MemGPT \citep{packer2023memgpt}, Mem0 \citep{chhikara2025mem0}, and MIRIX \citep{wang2025mirix} construct structured external memory with frozen LLMs. Benchmarks including LoCoMo \citep{maharana2024evaluating}, LongMemEval \citep{wu2024longmemeval}, PerLTQA \citep{du2024perltqa}, and MemoryAgentBench \citep{hu2026evaluating} pose each question once, typically after the full dialogue, so facts lost mid-dialogue are indistinguishable from ones never learned; our protocol instead evaluates the full question--time grid. Failure-aware benchmarks are also terminal: Memora \citep{uddin2026recall} penalizes reuse of invalidated memory (FAMA), and Bemula \citep{xie2026can} separates never-stored from forgotten facts via paired control dialogues. Both target \emph{desired} forgetting; we track the \emph{undesired} loss of still-valid facts per session. STAGE \citep{tian2026stage} reports the same symptom in screenplay understanding, where recursively self-updated character summaries lose coverage, showing the failure generalizes beyond dialogue. It evaluates prompted state tracking; our object is the \emph{trained memory builder}, and we turn the observation into fixed-denominator retention metrics for evaluation and a replay-based retention reward for training. 

\paragraph{RL for memory management.}

RL-trained memory builders differ in reward density and temporal coverage. Memory-R1 \citep{yan2026memory} and Mem-$\alpha$ \citep{wang2025memalpha} re-test the full history only at the trajectory end, too sparse to attribute a retention failure to its causing update; Mem-T \citep{yue2026memt} densifies this terminal signal via hindsight credit assignment over a memory operation tree, yet coverage stays terminal and retrieval is trained jointly rather than frozen. MemBuilder's \citep{shen2026membuilder} per-session synthetic QA with retrieval-attributed gradients (ADRPO) and CMI-Mem's \citep{wang2026cmi} information-gain term give dense credit but anchor to the current session's retrieval links and to newly written content, so neither re-tests old facts. Hy-Memory \citep{fei2026hymemory} likewise freezes the answer model and judge, but scores each probe only once at its window end ($\leq 5$ chunks) under fixed quotas and evaluates only endpoint QA. Memory-R2 \citep{yan2026memoryr2} fixes group-comparison fairness with shared-anchor local rerollouts, yet its global branch scores the \emph{terminal} memory on each session's evidence questions and its local branch the current session, so still no stepwise re-testing; this fairness fix is orthogonal to retention coverage and composable with MemRetain. Full per-step re-testing is unaffordable; MemRetain instead replays a budgeted, variance-selected set of historical questions against the candidate memory (\S\ref{sec:remem}), on the ADRPO substrate.

\paragraph{Forgetting and replay.}
Unlike parameter-level catastrophic forgetting in continual learning \citep{mccloskey1989catastrophic,kirkpatrick2017overcoming}, silent forgetting loses facts from an \emph{external, discrete} policy-rewritten store. Experience \citep{mnih2015human} and prioritized replay \citep{schaul2015prioritized} re-sample past transitions by expected learning signal (TD error); VPR borrows this signal-prioritization principle but ranks \emph{evaluation questions} by group-accuracy variance under prefix causality, neither of which arises in transition replay. ReMind \citep{qin2026remind} re-inserts mastered prompts into the RLVR batch (correct-set turnover): replayed items receive gradients and forgetting stays parameter-level, whereas our replayed questions are reward-side measurement probes, never trained on, and the lost object is stored content.

\section{Measuring Silent Forgetting}
\label{sec:metrics}

\subsection{Controlled Longitudinal Protocol}

A dialogue $D=(s_1,\dots,s_T)$ is processed sequentially by a memory builder $\pi_\theta$: at each session, the builder emits structured operations $o_t \sim \pi_\theta(\cdot \mid M_{t-1}, s_t)$, and a deterministic executor $\Gamma$ applies them, $M_t = \Gamma(M_{t-1}, o_t)$, with $M_0=\varnothing$. We snapshot $M_t$ at every $t$. The retriever $R$, answer model $A$, judge $J$, and their prompt templates are \emph{frozen across all systems} (templates: Appendix~\ref{app:prompts}); only the builder is trained. For a question $q$ with gold answer $a_q^\star$, per-timestep correctness is
\begin{equation}
y_q(t) = J\Big(A\big(q, R(q, M_t)\big), a_q^\star\Big) \in \{0,1\}.
\end{equation}
Metric differences thus reflect the memory alone.

\subsection{Question Eligibility and Windows}
\label{sec:grid}

\paragraph{Evidence and completion time.}
For each question $q$, the benchmark annotation supplies a single evidence set $\Ev(q)$: the atomic events that jointly entail $a_q^\star$. The evidence-completion time is the session of the last annotated evidence event,
\begin{equation}
t_q^\star = \max_{e \in \Ev(q)} \sess(e),
\end{equation}
where $\sess(e)$ is the session index of event $e$, so $q$ becomes answerable at $t_q^\star$; the observable window is
\begin{equation}
W(q) = T_{d(q)} - t_q^\star + 1 ,
\end{equation}
where $d(q)$ denotes the dialogue containing $q$ and $T_{d(q)}$ is its number of sessions. Because the annotation fixes one evidence set per question, $t_q^\star$, $W(q)$, and the evaluation grid $\mathcal{G} = \{(q,t) : t_q^\star \le t \le T_{d(q)}\}$ are dataset constants, identical for all systems: no system can shrink its own denominator. Each question is scored over its full window; adaptive probing and score-inflation safeguards are detailed in Appendix~\ref{app:metrics}.

\paragraph{Exclusions.}
Let $\mathcal{Q}_{\mathrm{raw}}$ denote the benchmarks' native questions. The retention evaluation set $\mathcal{Q}\subseteq\mathcal{Q}_{\mathrm{raw}}$ keeps only answerable questions with non-empty evidence, $\Ev(q) \neq \varnothing$; abstention questions (whose gold answer is ``unanswerable'') and answerable questions without evidence annotation are excluded. Exclusion statistics are reported per benchmark (Appendix~\ref{app:annotation}).

\subsection{Metrics}
\label{sec:metricdefs}

Define the prefix-conjunction indicator
\begin{equation}
p_q(t) = \prod_{s=t_q^\star}^{t} y_q(s),
\end{equation}
which is monotonically non-increasing in $t$: once retention breaks, it stays broken. The retention length $L(q) = \sum_{t=t_q^\star}^{T_{d(q)}} p_q(t)$ counts the consecutive sessions answered correctly from completion, with $0 \le L(q) \le W(q)$.

\paragraph{Acc@T.} End-point accuracy over all native benchmark questions $\mathcal{Q}_{\mathrm{raw}}$, following the endpoint QA evaluation practice of these benchmarks. The retention metrics below use the restricted set $\mathcal{Q}$.

\paragraph{Three-way decomposition.} Every question falls into exactly one category:
\begin{align}
\mathrm{Never}(q) &= 1 - p_q(t_q^\star) \\
\mathrm{Stable}(q) &= p_q(T_{d(q)}) \\
\mathrm{SilF}(q) &= p_q(t_q^\star) - p_q(T_{d(q)})
\end{align}
The rates average over $\mathcal{Q}$ and sum to one. SilF\% isolates retention loss from the distinct failure of never storing the needed information. \emph{Silent} names the failure's invisibility to existing write-time rewards and endpoint accuracy, not an extra condition in the definition; the grid protocol is what makes it observable. Because $p_q$ is a prefix conjunction, later recovery does not undo a break: the break window is a real service failure, and nMRL credits only the retained prefix. Never is judged strictly at $t_q^\star$: a question wrong at $t_q^\star$ but correct later still counts as Never.

\paragraph{nMRL.} The normalized Memory Retention Length is the fraction of grid cells spent in an unbroken retention state:
\begin{equation}
\mathrm{nMRL} = \frac{\sum_q L(q)}{\sum_q W(q)} \in [0,1].
\end{equation}
This exposure-weighted normalization rewards holding long-window questions and reaches $1$ for a perfect system.

\begin{figure}[t]
\centering
\includegraphics[width=\linewidth]{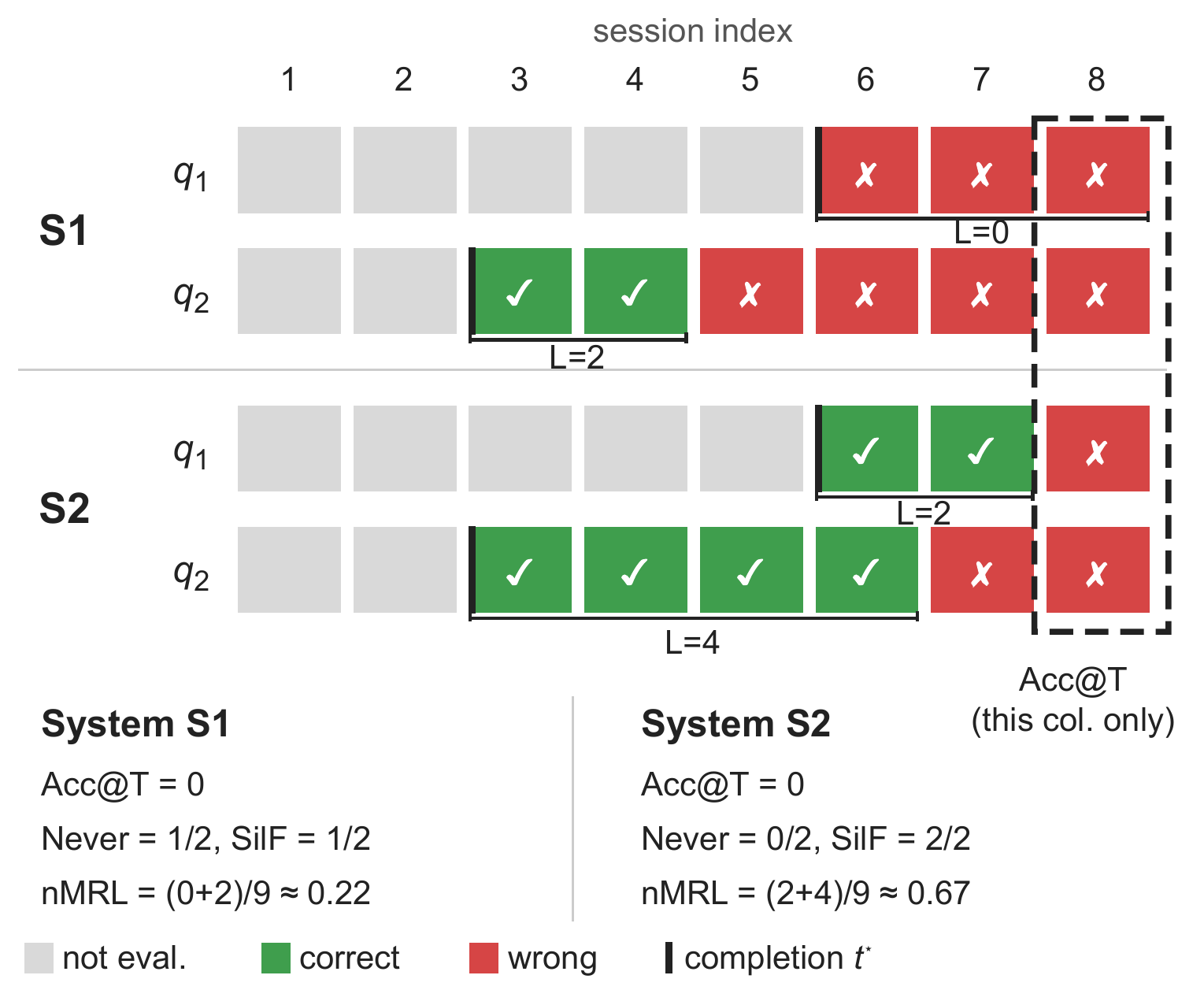}
\caption{Constructed illustration of what endpoint accuracy cannot see. $T{=}8$; $q_1$: $t^\star{=}6$, $W{=}3$; $q_2$: $t^\star{=}3$, $W{=}6$. Both systems fail both questions at the endpoint (Acc@T $=0$), yet S1 mixes Never with SilF while S2 is all SilF, and nMRL separates their retained lengths (bottom panels).}
\label{fig:accvt-nmrl}
\end{figure}

\paragraph{What endpoint accuracy cannot see.}
Figure~\ref{fig:accvt-nmrl} shows three layers of information that Acc@T discards: temporal coverage, failure attribution (Never versus SilF), and exposure-weighted partial credit. nMRL thus complements rather than replaces Acc@T, the user-facing ``answerable now'' quantity. Score inflation and degenerate policies are analyzed in Appendix~\ref{app:metrics}.

\section{MemRetain}
\label{sec:remem}

\begin{figure*}[t]
\centering
\includegraphics[width=\textwidth]{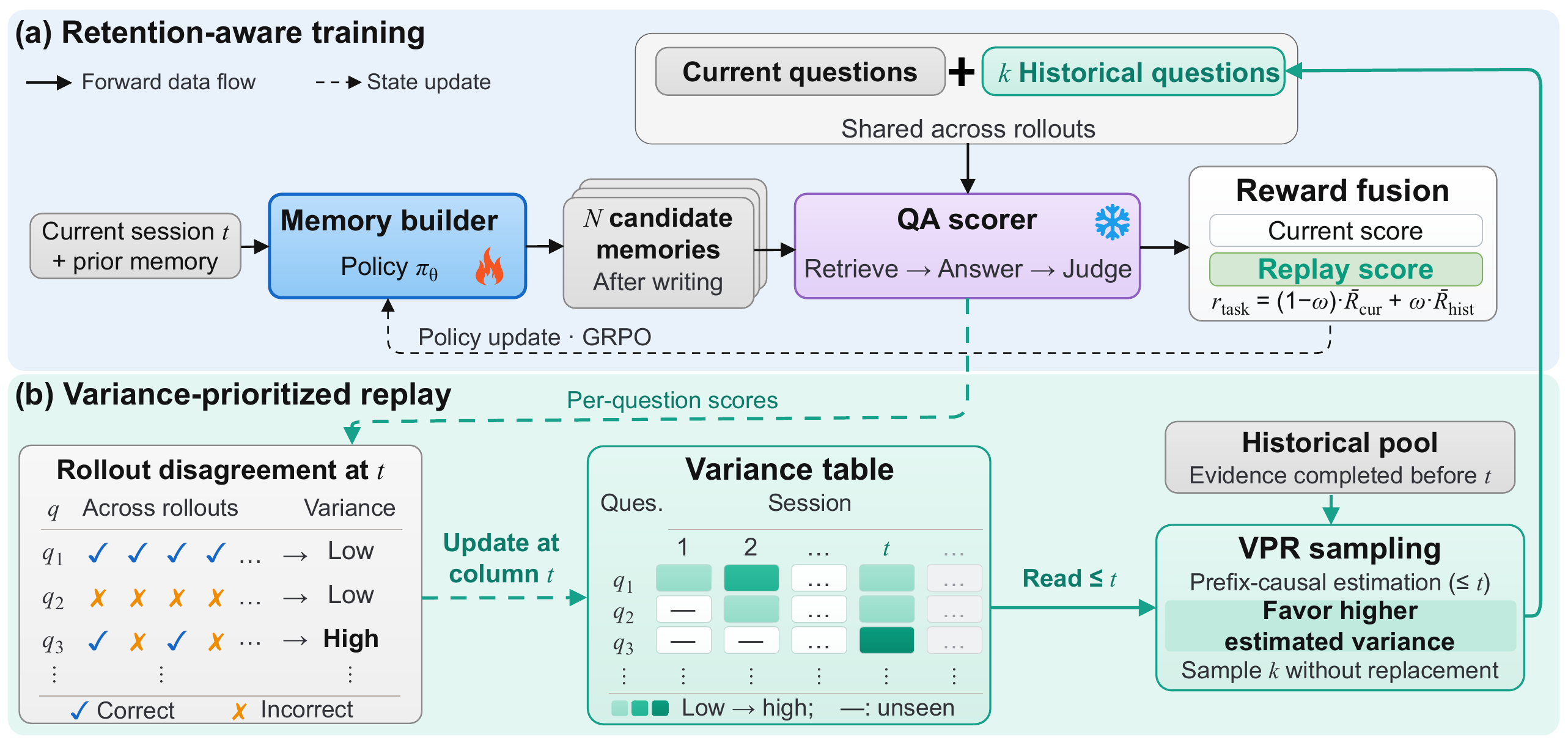}
\caption{MemRetain at session $t$. (a) Current and sampled historical questions are scored identically on the newly written memory; the two means fuse into the task reward (Eq.~\eqref{eq:fusion}). (b) VPR estimates variance prefix-causally (sessions $\le t$) and samples $k$ historical questions shared across rollouts; sampling reads the pre-update table, observations written back only after scoring.}
\label{fig:framework}
\end{figure*}

Figure~\ref{fig:framework} overviews MemRetain: a retention replay reward re-tests sampled historical questions against the new memory (\S\ref{sec:replay}), and VPR spends the budget on questions with cross-rollout disagreement (\S\ref{sec:vpr}). Both components are reward-side additions, independent of the underlying builder architecture.

\subsection{Preliminaries and Substrate}

We adopt the multi-dimensional memory of MemBuilder \citep{shen2026membuilder}: a fixed-size \emph{core} profile block always present in the answering context, plus append-oriented \emph{episodic}, \emph{semantic}, and \emph{procedural} stores (agent inputs, action spaces, and memory assembly: Appendix~\ref{app:substrate}). One policy $\pi_\theta$ serves four role-specific prompts; per session, the four outputs are applied to the same memory bank, so the four agents of a (session, rollout) share the task reward, while format gating and length penalties settle per agent (Appendix~\ref{app:reward}). Training uses GRPO \citep{shao2024deepseekmath}: for $N$ rollouts of the same prompt,
\begin{equation}
A_i = \frac{r_i - \mathrm{mean}(r_{1:N})}{\mathrm{std}(r_{1:N}) + \epsilon}.
\label{eq:grpo}
\end{equation}
The policy is updated with the clipped surrogate objective and a loss-side KL regularizer,
\begin{equation}
\begin{aligned}
\mathcal{L}(\theta) = {}& -\mathbb{E}\!\left[\min\!\left(\rho_i A_i,\ \mathrm{clip}(\rho_i, 1{\pm}\epsilon_{\mathrm{clip}}) A_i\right)\right] \\
& + \beta_{\mathrm{KL}}\,D_{\mathrm{KL}}(\pi_\theta \| \pi_{\mathrm{ref}}),
\end{aligned}
\label{eq:objective}
\end{equation}
where $\rho_i = \pi_\theta(o_i \mid x_i)/\pi_{\mathrm{old}}(o_i \mid x_i)$ is the importance ratio; the KL term is loss-side (k3 estimator, coefficient $\beta_{\mathrm{KL}}$, Appendix~\ref{app:hparams}). Eqs.~\eqref{eq:grpo}--\eqref{eq:objective} display the unweighted GRPO form: the inherited ADRPO attribution weight $\mathrm{attr}_i \in \{1, \alpha\}$ scales the normalized advantage before the update (Eq.~\eqref{eq:attr}, Appendix~\ref{app:reward}). Our substrate faithfully reproduces ADRPO's session-level QA reward and attribution weighting, both contributions of \citet{shen2026membuilder}; MemRetain leaves the optimizer unchanged and adds only reward-side components: the retention replay reward (\S\ref{sec:replay}) and its variance-prioritized selection, VPR (\S\ref{sec:vpr}).

\subsection{Retention Replay Reward}
\label{sec:replay}

At session $t$, questions split by evidence-completion session $t_q^\star$ into \emph{current} questions ($t_q^\star = t$; at most five, all evaluated) and \emph{historical} questions ($t_q^\star < t$), from which $k=5$ are sampled. Both traverse the same retrieve$\to$answer$\to$judge chain against the \emph{newly written} memory state $M_t$, so a historical question measures whether past answerability survives in that state. With $\bar{R}_{\mathrm{cur}}$ and $\bar{R}_{\mathrm{hist}}$ the mean 0/1 judge scores of the two sets, the session-level task reward is their convex combination with retention share $\omega$:

\begin{equation}
r_{\mathrm{task}} = (1-\omega)\,\bar{R}_{\mathrm{cur}} + \omega\,\bar{R}_{\mathrm{hist}},
\label{eq:fusion}
\end{equation}

where $\omega \in [0,1]$ is the retention share; a weighted \emph{average} rather than sum keeps the reward in $[0,1]$ regardless of question composition. Format gating, length penalty, and advantage-side attribution weighting follow MemBuilder \citep{shen2026membuilder}: edge cases and coefficients in Appendix~\ref{app:hparams}, the full reward--advantage chain in Appendix~\ref{app:reward}.

\subsection{Variance-Prioritized Replay}
\label{sec:vpr}

Uniform replay squanders its budget on \emph{signal-dead} questions, whose scores are constant across rollouts, adding a common offset that cancels in the group normalization (Eq.~\eqref{eq:grpo}). A question's accuracy variance across the $N$ rollouts is positive \emph{if and only if} it contributes differential retention signal, making variance the exact selection criterion (and a proxy for the group's total gradient, which also includes current-session variance). Variance-guided curricula for \emph{training} prompts \citep{jiang2025vcrl} share this signal principle; VPR ranks evaluation probes (never trained on) by retention risk, with prefix-causal, shrinkage-stabilized estimates. VPR maintains a global variance table, updated online from judge scores already computed for the reward, and samples historical questions by its estimates; the first epoch samples uniformly so the table is populated before variance-based selection begins (full training step: Appendix~\ref{app:hparams}, Algorithm~\ref{alg:memretain}).

\paragraph{Update.}

Each judged (question, session) cell yields one observation $z = p(1-p)$ per judged step, with $p$ the mean of its valid judge scores across the $N$ rollouts. Every question is judged as current at its source session and again when replayed. A cell's value $c$ is set at first observation and updated on re-observation across epochs,
\begin{equation}
c \leftarrow \beta\, z + (1-\beta)\, c.
\label{eq:ema}
\end{equation}

\paragraph{Estimate.}

The estimate at session $t$ uses only cells with $s \le t$: prefix-causality is a correctness requirement, since later cells reflect a further-aged memory. A second EMA, with the same $\beta = 0.3$, combines the cell values $c_{s_i}$ in ascending session order,
\begin{equation}
m \leftarrow \beta\, c_{s_i} + (1-\beta)\, m,
\label{eq:prefix}
\end{equation}
initialized at the earliest cell, so recent sessions weigh more. $m$ is shrunk toward the global cell mean $\mu$ (initialized at the empty-table prior $0.25$), $v_q = (n m + n_0 \mu)/(n + n_0)$ with $n_0 = 2$ (empirical Bayes pseudo-counts; \citealp{efron1973stein}), where $n$ counts all prefix observations, including repeats across epochs; unobserved questions receive $v_q = \mu$.

\paragraph{Sample.}

Estimates $v_q$ are min--max normalized within the historical pool $\mathcal{H}_t = \{q : t_q^\star < t\}$ to weights $w_q \in [0,1]$, and $k$ questions are drawn by Gumbel Top-$k$,
\begin{equation}
\mathrm{logit}_q = w_q / \tau + g_q, \quad g_q = -\log(-\log u_q),
\label{eq:gumbel}
\end{equation}
with $u_q \sim U(0,1)$, taking the $k$ largest logits, equivalent to Plackett--Luce sampling without replacement from $\mathrm{softmax}(w/\tau)$ (\citealp{luce1959choice,plackett1975analysis,kool2019stochastic}). Zero-weight questions keep a pure-noise exploration floor; $\tau$ controls the tilt (uniform as $\tau \to \infty$). 
All $N$ rollouts in a group share one draw and thus face the identical historical set, and the table is read-only during sampling.

\section{Experiments}
\label{sec:experiments}

\subsection{Experimental Setup}
\label{sec:setup}

\begin{table*}[t]
\centering
\footnotesize
\setlength{\tabcolsep}{0pt}

\setlength{\arrayrulewidth}{0.4pt}
\begin{tabular*}{\textwidth}{@{}l@{\extracolsep{\fill}} cccc|cccc|cccc@{}}
\toprule
 & \multicolumn{4}{c}{\textbf{LoCoMo}} & \multicolumn{4}{c}{\textbf{LongMemEval}} & \multicolumn{4}{c}{\textbf{PerLTQA}} \\
\cmidrule(lr){2-5}\cmidrule(lr){6-9}\cmidrule(lr){10-13}
\textbf{Method} & Acc@T$^{\uparrow}$ & Never$^{\downarrow}$ & SilF$^{\downarrow}$ & nMRL$^{\uparrow}$ & Acc@T$^{\uparrow}$ & Never$^{\downarrow}$ & SilF$^{\downarrow}$ & nMRL$^{\uparrow}$ & Acc@T$^{\uparrow}$ & Never$^{\downarrow}$ & SilF$^{\downarrow}$ & nMRL$^{\uparrow}$ \\
\midrule
\multicolumn{13}{l}{\emph{Retrieval only}} \\
RAG-Utterance & 75.28 & 22.07 & 7.49 & 74.63 & 74.75 & 20.63 & 5.56 & 79.36 & 71.67 & 19.13 & 5.14 & 77.46 \\
\midrule
\multicolumn{13}{l}{\emph{Prompted}} \\
Mem0 (deepseek-flash) & 79.66 & 17.58 & 6.12 & 79.85 & 85.00 & 13.23 & \underline{2.38} & 85.40 & 72.66 & 21.05 & 4.46 & 76.01 \\
MemBuilder (Qwen3-4B) & 74.77 & 22.92 & 6.32 & 74.32 & 63.50 & 32.54 & 5.56 & 67.20 & 75.73 & 16.26 & 4.82 & 80.02 \\
MemBuilder (Qwen3.8-flash) & \underline{82.83} & \underline{15.62} & \underline{4.04} & \underline{82.64} & \underline{86.00} & \underline{11.11} & 3.44 & \underline{88.77} & \underline{81.06} & \underline{13.94} & \textbf{3.15} & \underline{83.65} \\
MemBuilder (deepseek-flash) & \textbf{83.74} & \textbf{14.58} & \textbf{3.58} & \textbf{84.50} & \textbf{89.75} & \textbf{8.47} & \textbf{1.85} & \textbf{93.82} & \textbf{81.45} & \textbf{13.31} & \underline{3.40} & \textbf{84.05} \\
\midrule
\multicolumn{13}{l}{\emph{RL only (no SFT)}} \\
MemBuilder$^\dagger$ & 75.33 & 22.53 & 5.99 & 75.31 & 66.75 & 30.95 & 3.97 & 68.48 & 76.94 & \textbf{15.66} & 4.42 & 81.35 \\
CMI-Mem (4B)$^\ddagger$ & \underline{76.33} & \textbf{21.22} & 5.73 & \underline{76.86} & 68.25 & 29.63 & 3.70 & 71.45 & 76.54 & 16.61 & \underline{3.59} & 81.24 \\
Memory-R2 (7B)$^\ddagger$ & 69.94 & 28.84 & 7.10 & 67.72 & \textbf{73.00} & \textbf{24.87} & 3.44 & \textbf{75.82} & 68.15 & 24.13 & 5.55 & 71.88 \\
MemRetain-uniform (ours) & 75.98 & \underline{22.33} & \underline{5.40} & 75.43 & 67.00 & 30.69 & \underline{3.17} & 70.64 & \underline{77.09} & \textbf{15.66} & 4.15 & \underline{81.61} \\
\textbf{MemRetain-VPR (ours)} & \textbf{76.89} & 21.68 & \textbf{4.95} & \textbf{76.88} & \underline{68.75} & \underline{29.37} & \textbf{2.91} & \underline{72.54} & \textbf{77.35} & \underline{15.78} & \textbf{3.57} & \textbf{82.09} \\
\midrule
\multicolumn{13}{l}{\emph{SFT + RL}} \\
SFT only & 78.35 & 19.14 & 5.08 & 78.40 & 84.00 & 14.29 & 2.38 & 85.12 & 78.87 & 15.05 & 3.48 & 82.24 \\
MemBuilder$^\dagger$ & 79.66 & 18.62 & 5.14 & 79.45 & \underline{85.00} & \textbf{12.96} & 2.65 & 86.05 & 79.91 & 13.97 & 3.57 & 83.24 \\
MemRetain-uniform (ours) & \underline{80.76} & \underline{18.16} & \underline{3.97} & \underline{80.52} & \underline{85.00} & 14.02 & \underline{1.59} & \underline{86.97} & \underline{80.27} & \underline{13.82} & \underline{3.19} & \underline{83.94} \\
\textbf{MemRetain-VPR (ours)} & \textbf{81.87} & \textbf{17.51} & \textbf{3.45} & \textbf{80.69} & \textbf{85.75} & \underline{13.49} & \textbf{1.32} & \textbf{87.48} & \textbf{80.75} & \textbf{13.56} & \textbf{2.96} & \textbf{84.33} \\
\bottomrule
\end{tabular*}

\caption{Main results by training regime; all methods share evaluation sets and components (Acc@T on $\mathcal{Q}_{\mathrm{raw}}$; Never/SilF/nMRL on $\mathcal{Q}$, Appendix~\ref{app:annotation}). MemBuilder$^\dagger$ doubles as the RL-w/o-replay control. Best per regime in bold, second underlined (ties both marked). All metrics are reported in percent. $\mathrm{Stable}\% = 100 - \mathrm{Never}\% - \mathrm{SilF}\%$. $\dagger$~Our reproduction, trained in our environment. $\ddagger$~Authors' released models evaluated under our protocol.}
\label{tab:main}
\end{table*}

\paragraph{Benchmarks and training data.}
We evaluate on LoCoMo \citep{maharana2024evaluating}, LongMemEval \citep{wu2024longmemeval}, and PerLTQA \citep{du2024perltqa} under the protocol of \S\ref{sec:metrics}. 
Following MemBuilder's data construction \citep{shen2026membuilder}, we split LongMemEval into 50 dialogues for SFT, a separate 50 for RL, and 400 for evaluation; LoCoMo and PerLTQA are out-of-distribution test sets differing in format and domain. Session-level synthetic QA (construction: Appendix~\ref{app:prompts}) enters only the training reward (\S\ref{sec:remem}); all metrics use the benchmarks' native questions, unseen during training.

\paragraph{Baselines.}
We compare four groups (Table~\ref{tab:main}). (i)~\textbf{Retrieval only}: RAG-Utterance, raw dialogue utterances without memory construction. (ii)~\textbf{Prompted}: the same MemBuilder architecture and prompts driven by frozen LLMs (no memory-domain SFT), spanning Qwen3-4B-Instruct-2507 \citep{yang2025qwen3} (Qwen3-4B) to frontier models Qwen3.8-flash and deepseek-v4.1-flash-1017\citep{deepseekai2026deepseekv41flash} (deepseek-flash), plus Mem0 \citep{chhikara2025mem0} (deepseek-flash); capacity references under the identical protocol, not same-capacity competitors. (iii)~\textbf{RL only, no SFT}: MemBuilder \citep{shen2026membuilder} (our reproduction), which doubles as the \textbf{RL w/o replay} control (identical setup minus the retention term); CMI-Mem \citep{wang2026cmi} and Memory-R2 \citep{yan2026memoryr2} (authors' released models, our environment); and both MemRetain variants. (iv)~\textbf{SFT+RL}: SFT only; MemBuilder; and MemRetain with uniform replay and with VPR. All trained methods and CMI-Mem use Qwen3-4B; Memory-R2 uses a 7B backbone.

\paragraph{Evaluation components.}

All systems share one evaluation pipeline: the retriever $R$ (Qwen3-0.6B-embedding) returns the top-10 entries to the answer model $A$ (Qwen3.8-max); the judge $J$ is deepseek-flash.

\paragraph{Implementation.}
The memory builder starts from Qwen3-4B-Instruct-2507 (Qwen3-4B), SFT-initialized and then trained with GRPO on ROLL \citep{wang2025reinforcement} (learning rate $1\mathrm{e}{-6}$, $N=8$ rollouts per prompt, rollout batch $128$ prompts, one update per step, $5$ epochs). Replay: $k=5$, $\omega=0.3$; VPR: $\tau=0.2$, $\beta=0.3$, $n_0=2$, warmup $1$ epoch. Full hyperparameters in Appendix~\ref{app:hparams}.

% =====================================================================
\subsection{Main Results}
\label{sec:results}

The masking of Figure~\ref{fig:accvt-nmrl} also appears between baselines: replacing SFT-only training with the MemBuilder reproduction raises Acc@T by 1.31 points (78.35$\to$79.66) on LoCoMo while SilF rises from 5.08 to 5.14 (Table~\ref{tab:main}); an endpoint-only reading would miss the retention regression.

MemRetain-VPR improves over the MemBuilder control on every benchmark: SilF falls from 5.14 to 3.45 on LoCoMo ($-32.9\%$ relative), with consistent reductions on LongMemEval and PerLTQA, while Acc@T and nMRL also rise (Table~\ref{tab:main})---retention is not bought at the cost of endpoint accuracy (two real trajectories: Appendix~\ref{app:case}). VPR adds a further consistent gain over uniform replay on all three benchmarks. Relative to the control, Never\% rises slightly only on LongMemEval. RAG-Utterance and prompted Mem0 trail the SFT+RL MemRetain variants on retention (LoCoMo SilF 7.49 and 6.12 vs.\ 3.45 for VPR). The trained 4B VPR builder has lower SilF than every prompted reference on all three benchmarks, including frontier builders (3.45 vs.\ 3.58--4.04 on LoCoMo); the latter lead on Acc@T, the expected capacity trade-off. 

\subsection{Ablations}

\begin{figure*}[t]
\centering
\includegraphics[width=\textwidth]{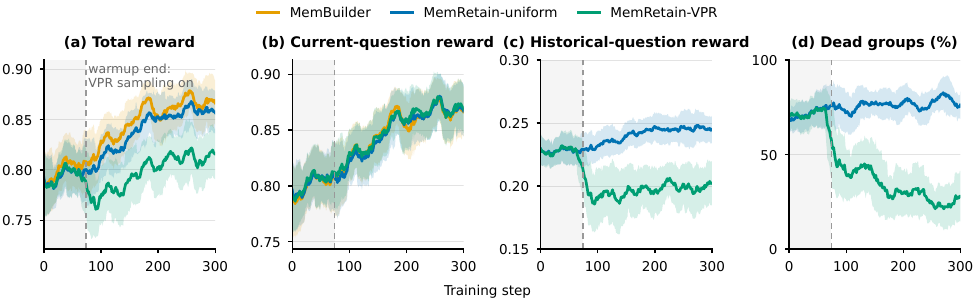}
\caption{Training dynamics (gray band: uniform warmup, dashed line its end). (a) Total reward (levels not comparable across methods). (b) Current-question reward (the current term of the mixed reward for MemRetain variants). (c) Historical replay component. (d) Fraction of signal-dead replay groups.}
\label{fig:retention-dynamics}
\end{figure*}

Removing SFT degrades every system (RL-only vs.\ SFT+RL, Table~\ref{tab:main}), consistent with SFT establishing format competence before RL. The replay gains persist in RL-only: LoCoMo SilF drops $5.99\to5.40$ (uniform) and further to $4.95$ (VPR). VPR also outperforms CMI-Mem on retention (LoCoMo SilF 4.95 vs.\ 5.73), suggesting explicit retention replay is not redundant with intrinsic information-gain rewards. In SFT+RL, MemBuilder$\to$uniform isolates the retention term (LoCoMo SilF $5.14\to3.97$) and uniform$\to$VPR the selection rule ($3.97\to3.45$). On LoCoMo, Acc@T and nMRL also rise along this chain (Table~\ref{tab:main}). In RL-only, Memory-R2 shows higher SilF than both MemRetain variants on all three benchmarks, consistent with its terminal-plus-local reward coverage leaving step-wise retention unsupervised; on LongMemEval, however, Never\% is lower while Acc@T and nMRL are higher (Table~\ref{tab:main}).

\subsection{Mechanism Analysis}
\label{sec:analysis}

\paragraph{Does VPR reduce dead groups?}

\textbf{Most uniform replay groups stay signal-dead; VPR cuts dead replay groups by two thirds.} Figure~\ref{fig:retention-dynamics}(d) tracks the dead-group fraction over training: a \emph{replay group} is one (dialogue, session) cell judged on $N{=}8$ rollouts over its $k{=}5$ replayed questions, and is \emph{signal-dead} when all rollouts receive the identical history-judge score, so the historical component is constant and contributes no differential retention signal, though the group may still learn from current-session variance. Under uniform sampling the fraction stays at ${\sim}75\%$ throughout training. VPR starts at the same level during the first-epoch warmup, when both variants sample uniformly, then drops sharply once variance-based selection begins, settling near ${\sim}24\%$. Figure~\ref{fig:retention-dynamics}(b) checks the price: current-question reward under the shared recipe stays matched across all three methods (rising from ${\sim}0.79$ to ${\sim}0.87$), so reallocating the replay budget does not sacrifice current-session competence. The VPR dip in total reward after warmup (Figure~\ref{fig:retention-dynamics}(a)) therefore lives entirely in the historical component (c): it marks the switch to harder, high-variance questions, not a regression; end-task capability is adjudicated in Table~\ref{tab:main}.

\paragraph{Hyperparameter sensitivity.}

Table~\ref{tab:sensitivity} reports end-task sensitivity to the replay budget $k$ (historical questions replayed per step) and the retention share $\omega$ (weight on the historical reward) on LoCoMo. $k=5$ and $\omega=0.3$ are interior optima: smaller budgets re-test too little, larger ones dilute the gradient and raise judging cost; $\omega=0.1$ barely differs from no replay, while $\omega \geq 0.5$ under-weights current-session competence and degrades retention, confirming that retention is a regularizer on the write-time objective, not a replacement for it. 
\begin{table}[th]
\centering
\small
\begin{tabular}{lcccc}
\toprule
\textbf{LoCoMo} & Acc@T$\uparrow$ & Never\%$\downarrow$ & SilF\%$\downarrow$ & nMRL$\uparrow$ \\
\midrule
$k=3$  & 80.16 & 17.90 & 4.95 & 79.90 \\
$k=5$  & \textbf{81.87} & \textbf{17.51} & \textbf{3.45} & 80.69 \\
$k=10$ & 80.92 & 18.03 & 4.36 & \textbf{80.73} \\
$k=15$ & 80.41 & 18.23 & 4.10 & 79.72 \\
\midrule
$\omega=0.1$ & 79.15 & 19.21 & 5.01 & 78.32 \\
$\omega=0.3$ & \textbf{81.87} & \textbf{17.51} & \textbf{3.45} & \textbf{80.69} \\
$\omega=0.5$ & 80.41 & 18.68 & 3.65 & 80.66 \\
$\omega=0.7$ & 81.10 & 18.03 & 4.04 & 80.41 \\
\bottomrule
\end{tabular}
\caption{Sensitivity to replay budget $k$ (top, $\omega{=}0.3$) and retention share $\omega$ (bottom, $k{=}5$), MemRetain-VPR on LoCoMo. Best per block in bold.}
\label{tab:sensitivity}
\end{table}

\section{Conclusion}

We identified silent forgetting, the loss of previously answerable questions as a side effect of memory maintenance, as a failure mode invisible to existing write-time rewards for long-term memory construction. We formalized it with a fixed-denominator longitudinal protocol (Never / Stable / SilF and nMRL) and proposed MemRetain, which replays historical questions as a retention reward and selects them by cross-rollout answer variance. Across LoCoMo, LongMemEval, and PerLTQA, MemRetain lowers SilF by 1.69, 1.33, and 0.61 points and raises both Acc@T and nMRL over the MemBuilder baseline (RL without replay), with variance-prioritized selection consistently ahead of uniform replay, showing that making forgetting visible to training substantially reduces it.

\section*{Limitations}

\paragraph{Sampling design.} VPR concentrates the replay budget on gradient-informative questions; re-testing questions whose scores are constant across rollouts would add no differential signal, so skipping them sacrifices little (Table~\ref{tab:main}). We fix $\tau=0.2$ without a temperature sweep and leave rank-based normalization to future work. 

\paragraph{Annotation and judge dependence.} The protocol takes the benchmarks' evidence annotations as given and relies on an LLM judge, so residual annotation noise and judge bias remain. The prefix-conjunction rule assumes monotone retention in both directions: a question that dips mid-window and later recovers is still counted as SilF, and one wrong at completion but correct later is counted as Never. Late recovery is unlikely in practice, since subsequent writes add competing entries that dilute retrieval; residual cases reduce to evidence-annotation noise. Evaluation uses only native questions, but the replay reward uses synthetic QA, whose distribution may not cover all native question types.

\paragraph{Scope.} Both components are reward-side additions, independent of the memory architecture (VPR assumes group-based rollouts); our experiments, however, cover a single 4B backbone and one architecture, so generality to other scales and formats remains untested.

\bibliography{custom}

\appendix

\section{Metric Properties and Safeguards}
\label{app:metrics}

Full definitions are given in \S\ref{sec:metricdefs}. Sanity properties: $0 \le L(q) \le W(q)$; $L(q)=W(q) \iff p_q(T_{d(q)})=1$; $\mathrm{Never}+\mathrm{Stable}+\mathrm{SilF}=1$.

\paragraph{Adaptive probing.}
A correct endpoint answer certifies the full window under the monotone-retention assumption (a fact, once lost, stays lost); only endpoint failures are scanned forward from $t_q^\star$ to the first wrong answer, fixing $L(q)$ and the failure category. Under this assumption, this yields the same statistics as exhaustive probing at a fraction of the judging cost.

\paragraph{Non-gameability.}
SilF\% alone is acquisition-mix dependent: a policy that never stores hard-to-retain facts converts would-be SilF questions into Never, lowering SilF\% without retaining better. The joint criterion closes this loophole: such questions carried partial retention credit ($L>0$), so converting them to Never ($L=0$) necessarily lowers nMRL. As a robustness check, the acquisition-conditional rate SilF/(Stable+SilF) falls in step with the unconditional rate (LoCoMo: $6.32\to4.18$ vs.\ $5.14\to3.45$ for MemBuilder$\to$VPR), ruling out an acquisition-mix artifact. Hoarding is likewise bounded: an append-only policy that never consolidates pays the length penalty in the training reward, and the fixed retrieval depth dilutes recall as the store grows, so hoarding is penalized by the very eviction pathway our metrics measure. Our claim requires Acc@T not decreasing, SilF\% decreasing, and nMRL increasing; Never\% is reported per benchmark rather than gated (\S\ref{sec:results}). 

\section{Exclusion Statistics}
\label{app:annotation}

Table~\ref{tab:exclusion} gives the eligibility ledger per benchmark; all counts are dataset constants, identical for every system. Acc@T is computed on $\mathcal{Q}_{\mathrm{raw}}$, scoring abstention items against their ``unanswerable'' gold answer; the retention metrics use $\mathcal{Q}$. Abstention items (LoCoMo category~5, LongMemEval \_abs) are excluded from $\mathcal{Q}$ even where the release annotates spans for them: those spans mark trap sentences, not answer evidence, matching the gold-answer convention of the judge. Among answerable questions, exclusions are annotation gaps: 4 LoCoMo category-3 reasoning questions cite no source sentence, and 1{,}223 PerLTQA persona/relationship questions do not map to dialogue sessions in our LoCoMo-format conversion---hence PerLTQA's nonzero exclusion rate despite having no abstention items. LongMemEval counts use the test split.

\begin{table}[h]
\centering
\small
\setlength{\tabcolsep}{0pt}
\begin{tabular*}{\columnwidth}{@{\extracolsep{\fill}}lrrrrr}
\toprule
Benchmark & $|\mathcal{Q}_{\mathrm{raw}}|$ & Abst. & No ev. & $|\mathcal{Q}|$ & Excl. \\
\midrule
LoCoMo & 1986 & 446 & 4 & 1536 & 22.7\% \\
LongMemEval & 400 & 22 & 0 & 378 & 5.5\% \\
PerLTQA & 8316 & 0 & 1223 & 7093 & 14.7\% \\
\bottomrule
\end{tabular*}
\caption{Eligibility ledger. $\mathcal{Q}_{\mathrm{raw}}$: all native questions; Abst.: abstention questions; No ev.: answerable questions without evidence annotation; $|\mathcal{Q}|$: retention evaluation set; Excl.: $(|\mathcal{Q}_{\mathrm{raw}}|-|\mathcal{Q}|)/|\mathcal{Q}_{\mathrm{raw}}|$.}
\label{tab:exclusion}
\end{table}

\section{Hyperparameters}
\label{app:hparams}

\begin{table}[h]
\centering
\small
\setlength{\tabcolsep}{0pt}
\begin{tabular*}{\columnwidth}{@{}l@{\extracolsep{\fill}}l@{}}
\toprule
Hyperparameter & Value \\
\midrule
Backbone & Qwen3-4B-Instruct-2507 \\
Dialogues (SFT / RL) & 50 / 50 (LongMemEval) \\
Sessions / synth.\ QA pairs & ${\sim}2{,}400$ / ${\sim}11{,}900$ \\
Synthetic QA generator & Qwen3.8-flash \\
SFT lr / batch / epochs & $1\mathrm{e}{-6}$ / 16 / 5 \\
RL algorithm & GRPO \\
KL loss coefficient $\beta_{\mathrm{KL}}$ & 0.02 \\
Clip ratio $\epsilon_{\mathrm{clip}}$ & 0.2 \\
Learning rate & $1\mathrm{e}{-6}$ \\
Rollouts per prompt $N$ & 8 \\
Training epochs & 5 \\
Replay budget $k$ & 5 \\
Current-question cap & 5 \\
Retention share $\omega$ & 0.3 \\
VPR temperature $\tau$ & 0.2 \\
EMA coefficient $\beta$ & 0.3 \\
Pseudo-counts $n_0$ & 2 \\
Min rollouts per obs. & 2 \\
VPR warmup & 1 epoch \\
Empty-table prior & 0.25 \\
Length penalty $\lambda_{\mathrm{len}}$ & 0.8 \\
Attribution $\alpha$ & 4.0 \\
Hardware & 32 GPUs \\
\bottomrule
\end{tabular*}
\caption{Training and sampling hyperparameters.}
\end{table}

\paragraph{Reward edge cases and inherited components.} If one question type is empty, its share in Eq.~\eqref{eq:fusion} is renormalized onto the non-empty type (at $t=1$ there is no history, so the reward reduces to $\bar{R}_{\mathrm{cur}}$); if both sets are empty the reward is $0$, not a neutral value. An invalid output format zeroes only that agent's reward. The length penalty enters multiplicatively with coefficient $\lambda_{\mathrm{len}}$ (table above), and attribution weighting follows ADRPO unchanged, acting on post-normalization advantages rather than on the reward.

\subsection{Reward and Advantage Computation}
\label{app:reward}

Each training sequence $i$ is one (session, rollout, agent) triple. The session-shared task reward $r_{\mathrm{task}}$ is Eq.~\eqref{eq:fusion} with the empty-side renormalization above; the per-sequence reward follows MemBuilder's gated, length-penalized form \citep{shen2026membuilder}:
\begin{equation}
r_i = \mathbb{1}[\mathrm{valid}_i] \cdot r_{\mathrm{task}} \cdot (1 - \lambda_{\mathrm{len}}\, \ell_{a(i)}),
\label{eq:reward}
\end{equation}
where $\mathbb{1}[\mathrm{valid}_i]$ zeroes malformed JSON, missing fields, or undefined actions for that agent only, $\lambda_{\mathrm{len}}=0.8$, and $\ell_{a(i)} \in [0,1]$ is the length penalty of the agent's memory type, counted on content actually written to the bank. For core, with $n$ the token count of the rewritten block (we penalize the block size rather than MemBuilder's per-step increment):
\begin{equation}
\ell_{\mathrm{core}}(n) = \begin{cases} 0 & n \le 150 \\ (n-150)/250 & 150 < n < 400 \\ 1 & n \ge 400 \end{cases}
\label{eq:pen-core}
\end{equation}
For the other three types, with $n, \hat{n}$ the policy and expert written-token counts and $\eta = n/\hat{n}$, the penalty is zero whenever $|n-\hat{n}| < 200$; otherwise
\begin{equation}
\ell_{\mathrm{typed}}(\eta) = \begin{cases} 0 & \eta \in [0.5, 1.3] \\ (\eta-1.3)/0.7 & 1.3 < \eta < 2.0 \\ (0.5-\eta)/0.3 & 0.2 < \eta < 0.5 \\ 1 & \text{otherwise} \end{cases}
\label{eq:pen-typed}
\end{equation}
Attribution (ADRPO): the dominant type is the one with the most retrieval hits over the evaluated questions (ties resolve to episodic); with $\alpha = 4.0$,
\begin{equation}
\mathrm{attr}_i = \begin{cases} \alpha & a(i) = \mathrm{dominant},\ a(i) \neq \mathrm{core} \\ 1 & \text{otherwise} \end{cases}
\label{eq:attr}
\end{equation}
which scales the normalized advantage before it enters Eq.~\eqref{eq:objective}---equivalently weighting the surrogate loss, since $\mathrm{attr}_i > 0$---and never enters $r_i$; the KL regularizer likewise stays loss-side. Group normalization uses the sample standard deviation with $\epsilon = 10^{-6}$. The sequence-level advantage is broadcast to all tokens (reward placed at EOS, $\gamma=1$), and losses aggregate sequence-mean-then-token-mean.

\begin{algorithm}[t]
\caption{One MemRetain training step with VPR}
\label{alg:memretain}
\small
\begin{algorithmic}[1]
\REQUIRE $\{(s_t)\}$; $\pi_\theta$; step $i$; warmup $W_0$
\STATE $\mathcal{V}$ frozen for draw; written after policy update
\FOR{each session $t$ in batch}
  \FOR{rollout $r = 1..N$}
    \STATE four agents emit $o_t^{(r)}$
    \STATE $M_t^{(r)} \leftarrow \Gamma(M_{t-1}, o_t^{(r)})$
  \ENDFOR

  \IF{$i < W_0$}
    \STATE draw $k$ historical uniformly
  \ELSE
    \STATE $v_q \leftarrow$ prefix-causal EMA + shrunk estimate
    \STATE min--max normalize; Gumbel Top-$k$
  \ENDIF
  \STATE judge current ($\leq 5$, all) + historical on $M_t^{(r)}$
  \STATE $r_{\mathrm{task}}^{(r)} \leftarrow$ Eq.~\eqref{eq:fusion}; format gate; length penalty
\ENDFOR
\STATE GRPO normalize (Eq.~\eqref{eq:grpo}); ADRPO attribution; update
\FOR{each judged $(q,t)$}
  \STATE $p \leftarrow$ mean of valid scores over rollouts
  \STATE $\mathcal{V}.\mathrm{observe}(q,t,p(1-p))$ if $\geq 2$ valid
  \STATE cell value EMA-updated (Eq.~\eqref{eq:ema})
\ENDFOR

\end{algorithmic}
\end{algorithm}

\section{Memory Construction Details}
\label{app:substrate}

\paragraph{Memory structure.}
The bank has four components: a bounded \emph{core} profile block (5{,}000 characters; identity, preferences, personality, key relationships), always included in the answering context, and three vector-store entry types---\emph{episodic} (time-stamped events, ``YYYY-MM-DD: summary | details''), \emph{semantic} (user-specific facts, common knowledge excluded), and \emph{procedural} (numbered-step routines)---each entry embedded independently, with no size limit.

\paragraph{Build phase.}
The substrate follows MemBuilder \citep{shen2026membuilder}: one policy serves four role-specific prompts, one per type. Each agent receives the current session plus relevant existing memories (the full core block; for the other three, the top-20 entries retrieved by similarity to the session) and emits JSON operations (Table~\ref{tab:actions}); a deterministic executor applies the four outputs to the same bank. When the core block exceeds capacity, the same policy compresses it, preserving identity, relationships, and preferences (a second, more aggressive pass if needed). The compression template is shown in Figure~\ref{fig:prompt-compress}. Since UPDATE/MERGE never delete referenced entries, information loss arises only from lossy core rewrites and compression, and from retrieval dilution as the stores grow---the eviction pathway our metrics measure (\S\ref{sec:metrics}).

\begin{table}[h]
\centering
\small
\setlength{\tabcolsep}{3pt}
\begin{tabular}{@{}>{\raggedright\arraybackslash}p{0.18\columnwidth}>{\raggedright\arraybackslash}p{0.27\columnwidth}>{\raggedright\arraybackslash}p{0.45\columnwidth}@{}}
\toprule
Type & Actions & Semantics \\
\midrule
Core & APPEND, REPLACE, REWRITE & Append a fragment, replace an exact span, or rewrite the whole block. \\
Episodic & ADD, UPDATE, MERGE & Add a time-stamped event; UPDATE links a follow-up, MERGE a timeline summary---both keep source entries. \\
Semantic & ADD, UPDATE, SKIP & Add or revise a user-specific fact; SKIP bypasses common knowledge. \\
Procedural & ADD, UPDATE & Add or revise a routine. \\
\bottomrule
\end{tabular}
\caption{Action spaces of the four agents (inherited from MemBuilder). Core emits at most one operation per session; the other three emit operation lists.}
\label{tab:actions}
\end{table}

\paragraph{Answer phase.}
The answering context assembles the full core block plus the top-10 entries retrieved by similarity to the question (components: \S\ref{sec:setup}); the same retrieve$\to$answer$\to$judge chain scores current and replayed questions (\S\ref{sec:replay}). Valid outputs require well-formed JSON, a defined action, required fields, and existing UPDATE/MERGE references; otherwise that agent's reward is zero (Appendix~\ref{app:hparams}).

\clearpage

\section{Case Study: Real Silent-Forgetting Trajectories}
\label{app:case}

We dissect two real trajectories on which the MemBuilder reproduction is correct at the evidence checkpoint but wrong at the endpoint while MemRetain-VPR remains correct: a vanished entry and an ingredient list eroded by later writes. Both systems run under the identical protocol (\S\ref{sec:setup}); quotations preserve the log wording up to typesetting and elision (\ldots).

\subsection{A Vanished Entry: Bowling}
\label{app:case-bowling}

The question asks: ``Which recreational activity was James pursuing on March 16, 2022?'' (gold: \emph{bowling}). Its evidence is turn D1:26 of LoCoMo sample conv-47 \citep{maharana2024evaluating}, session~1 (3:47 pm on 17 March, 2022):
\begin{quote}
\small
D1:26 [James]: ``I'll be looking forward to it. By the way, yesterday I went bowling and got 2 strikes. I love bowling!''
\end{quote}
``Yesterday'' relative to the session date fixes March 16, which is exactly what the question tests. Table~\ref{tab:case-trajectory} traces the answers: MemBuilder is correct at sessions 1--6, its session-6 answer even quoting the dated memory entry; at session~7 the date anchor is gone, and the endpoint answer abstains. Table~\ref{tab:case-bowling} contrasts the endpoint retrieval: no bowling-related entry survives in MemBuilder's top-10, while MemRetain-VPR retains the original entry, date derivation included.

\begin{center}
\begin{minipage}{\columnwidth}
\centering
\small
\setlength{\tabcolsep}{3pt}
\begin{tabular}{@{}p{0.22\columnwidth}p{0.20\columnwidth}p{0.50\columnwidth}@{}}
\toprule
Sessions & Verdict & Answer excerpt (verbatim) \\
\midrule
s1--s6 \mbox{(03-17} $\to$ \mbox{04-20)} & \mbox{6$\times$ correct} & s6: ``According to the memory from March 17, 2022, James mentioned that `yesterday' (i.e., March 16) he went bowling and got 2 strikes \ldots'' \\
s7 (04-23, first failure) & wrong & ``\ldots also mention a bowling outing, but neither activity is specifically dated to March 16, 2022. \ldots'' \\

s31 \mbox{(endpoint)} & wrong & ``Not answerable. The memories do not contain specific information about what James was doing on March 16, 2022. \ldots'' \\
\bottomrule
\end{tabular}
\captionof{table}{MemBuilder answer trajectory for the bowling question (conv-47). The session-6 answer quotes the dated entry, evidencing that it was stored and retrievable early in the dialogue. Probing stops at the first failure (session~7); the rest of the window is counted as lost under the prefix-conjunction rule without re-probing (Appendix~\ref{app:metrics}).}
\label{tab:case-trajectory}
\end{minipage}
\end{center}

\begin{center}
\begin{minipage}{\columnwidth}
\centering
\small
\setlength{\tabcolsep}{3pt}
\begin{tabular}{@{}p{0.46\columnwidth}p{0.46\columnwidth}@{}}
\toprule
\mbox{MemBuilder} & \mbox{MemRetain-VPR} \\
\midrule
\multicolumn{2}{@{}l@{}}{\emph{Endpoint retrieval (top-10)}} \\
No bowling-related entry. The closest hit is a later, undated gaming entry: ``[EPISODIC] 2022-03-20 21:26: James explored different gaming styles to challenge himself \ldots'' & The original entry survives (created 2022-03-17, rank~5): ``[EPISODIC] 2022-03: James played bowling and got two strikes | Details: Yesterday from conversation date of 3:47 pm on 17 March, 2022 (2022-03-16), James went bowling and got 2 strikes. He said he loves bowling.'' \\
\midrule
\multicolumn{2}{@{}l@{}}{\emph{Endpoint answer}} \\
``Not answerable. The memories do not contain specific information about what James was doing on March 16, 2022. \ldots'' & ``On March 16, 2022, James went \textbf{bowling}, where he got two strikes. He mentioned that he loves bowling.'' \\
\midrule
\multicolumn{2}{@{}l@{}}{\emph{Judge reason}} \\
``The gold answer specifies bowling, but the generated answer says it is not answerable, so it failed to provide the known information.'' & ``The generated answer states James went bowling on March 16, 2022, matching the gold answer.'' \\
\bottomrule
\end{tabular}
\captionof{table}{Endpoint contrast for the bowling question: memory entries, answers, and judge reasons under the shared protocol.}
\label{tab:case-bowling}
\end{minipage}
\end{center}

The retention reward replays synthetic historical QA during training, teaching the builder to preserve old facts under rewriting; the learned policy keeps this dated entry, which later writes would otherwise absorb or evict.

\subsection{An Eroded Detail: Ice-Cream Recipe}
\label{app:case-recipe}

The question asks: ``What are the main ingredients of the ice cream recipe shared by Nate?'' (gold: coconut milk, vanilla extract, sugar, salt). Its evidence is turn D8:19 of LoCoMo sample conv-42, session~8 (6:44 pm on 17 April, 2022):
\begin{quote}
\small
D8:19 [Nate]: ``No prob. I made it with coconut milk, vanilla extract, sugar, and a pinch of salt. After chilling it in the fridge, I put it in the ice cream maker and froze it until it was scoopable.''
\end{quote}

MemBuilder lists all four ingredients at sessions 8--19 (Table~\ref{tab:case-recipe-trajectory}); at session~20 (5 September, 2022) the list is gone and only coconut milk remains, and the endpoint answer offers vague mix-ins instead of the missing ingredients. MemRetain-VPR remains correct. Table~\ref{tab:case-recipe} shows why: MemBuilder's top-10 carries only vague successors that name coconut milk alone, while VPR's top-10 includes later episodes that still list all four ingredients.

\noindent\begin{minipage}{\columnwidth}
What diverges is whether later writes preserve the recipe's details: MemBuilder's successors omit the ingredient list and crowd the top-10 with vague look-alikes, whereas the replay-trained builder keeps the details in its later entries, so the answer stays reachable within the retrieval window.\par
\medskip
\centering
\small
\setlength{\tabcolsep}{3pt}
\begin{tabular}{@{}p{0.22\columnwidth}p{0.20\columnwidth}p{0.50\columnwidth}@{}}
\toprule
Sessions & Verdict & Answer excerpt (verbatim) \\
\midrule
s8--s19 \mbox{(04-17} $\to$ \mbox{08-22)} & \mbox{12$\times$ correct} & s19: ``Based on the dairy-free coconut-milk ice cream recipe shared by Nate (with Joanna), the main ingredients are: 1. \textbf{Coconut milk} (the base ingredient) 2. \textbf{Vanilla extract} 3. \textbf{Sugar} 4. \textbf{A pinch of salt}'' \\
s20 (09-05, first failure) & wrong & ``Based on the retrieved memories, the specific full list of main ingredients for the ice cream recipe is not detailed. \ldots Beyond that, no complete ingredient list is provided in the memories.'' \\
s29 \mbox{(endpoint)} & wrong & ``Based on the available memories, the main ingredient of Nate's ice cream recipe is \textbf{coconut milk}, making it a dairy-free/vegan ice cream. \ldots However, the memories do not provide a complete, detailed list of all specific ingredients beyond coconut milk and the unspecified mix-ins.'' \\
\bottomrule
\end{tabular}
\captionof{table}{MemBuilder answer trajectory for the recipe question (conv-42). Probing stops at the first failure (session~20); the rest of the window is counted as lost under the prefix-conjunction rule without re-probing (Appendix~\ref{app:metrics}).}
\label{tab:case-recipe-trajectory}
\end{minipage}

\begin{center}
\begin{minipage}{\columnwidth}
\centering
\small
\setlength{\tabcolsep}{3pt}
\begin{tabular}{@{}p{0.46\columnwidth}p{0.46\columnwidth}@{}}
\toprule
\mbox{MemBuilder} & \mbox{MemRetain-VPR} \\
\midrule
\multicolumn{2}{@{}l@{}}{\emph{Endpoint retrieval (top-10)}} \\
No entry carries the full ingredient list. The top hit is a vague successor: ``[PROCEDURAL] Coconut milk ice cream with colorful mix-ins | Steps: 1. Prepare colorful bowls of coconut milk ice cream. 2. Add mix-ins to the ice cream for a `nice kick.' \ldots'' & Later episodes still carry the full list (rank~4): ``[EPISODIC] 2022-11-03: Nate made lactose-free coconut-milk ice cream | Details: \ldots Nate made ice cream using coconut milk, vanilla extract, sugar, and a pinch of salt. \ldots'' \\
\midrule
\multicolumn{2}{@{}l@{}}{\emph{Endpoint answer}} \\
``Based on the available memories, the main ingredient of Nate's ice cream recipe is \textbf{coconut milk} \ldots The recipe also includes \textbf{colorful mix-ins} that give the ice cream `a nice kick.' \ldots'' & ``The main ingredients of Nate's dairy-free coconut-milk ice cream recipe are \textbf{coconut milk, vanilla extract, sugar, and a pinch of salt}. He chills the mixture in the refrigerator, puts it in an ice cream maker, and freezes it until scoopable.'' \\
\midrule
\multicolumn{2}{@{}l@{}}{\emph{Judge reason}} \\
``The gold answer lists coconut milk, vanilla extract, sugar, and salt, but the generated answer only mentions coconut milk and unspecific mix-ins and states the full list is unavailable, so it fails to provide the requested main ingredients.'' & ``The generated answer lists the same ingredients as the gold answer: coconut milk, vanilla extract, sugar, and salt.'' \\
\bottomrule
\end{tabular}
\captionof{table}{Endpoint contrast for the recipe question (conv-42): MemBuilder's top-10 successors omit the ingredient list, VPR's keep it.}
\label{tab:case-recipe}
\end{minipage}
\end{center}

\clearpage
\section{Prompts}
\label{app:prompts}

The four builder-agent templates and the core-compression prompt \citep{shen2026membuilder} are reproduced below: line breaks and indentation are adjusted, bullet lists are reflowed into prose, long illustrative JSON payloads are elided (...), and non-English glosses are omitted; all instructions and requirements are otherwise reproduced verbatim from the templates used in our implementation. Braced fields (e.g., \texttt{\{content\}}, \texttt{\{\{var\}\}}) mark runtime placeholders, filled with, e.g., length limits, the current memory state, retrieved entries, session messages, and the conversation timestamp; the answer and judge prompts (Figures~\ref{fig:prompt-answer} and~\ref{fig:prompt-judge}) follow the same convention.

\paragraph{Synthetic session-level QA.}
For each training session $t$, the generator receives (i) the memory state strictly before $t$---the core block plus the top-20 entries retrieved by similarity to the session, split by type---(ii) the session text and its timestamp, and (iii) the top-20 most similar \emph{future} utterance pairs---two adjacent turns each---of the same dialogue, precomputed offline; the prompt's \texttt{\{future\_sessions\}} block is filled with these fragments rather than whole sessions. It emits 5 questions per session. Relative to MemBuilder's generator \citep{shen2026membuilder}, we add input (iii) and rules 8--10 of Figure~\ref{fig:prompt-qa}: because replayed questions are re-asked at arbitrary later sessions, their gold answers must be time-invariant. The future fragments serve only to veto questions whose answers would later be contradicted; they are never an answer source and never enter the memory, the reward, or evaluation. A failed replay thus measures loss of retained information, not a legitimate later update.

\begin{figure*}[t]
\centering
\setlength{\fboxsep}{6pt}
\setlength{\parskip}{0pt}
{\setlength{\fboxsep}{4pt}\colorbox{black}{\parbox{\dimexpr\textwidth-8pt\relax}{\color{white}\small\textbf{Core Memory Agent Prompt}}}}\par
\nointerlineskip
\fbox{\begin{minipage}{\dimexpr\textwidth-2\fboxsep-2\fboxrule\relax}
\small
\setlength{\baselineskip}{9.5pt}
\setlength{\parindent}{0pt}
\setlength{\parskip}{1.5pt}
You are the Core Memory Manager. Your role is to analyze user messages and extract fundamental information about the user that will be beneficial in future conversations.

Current Core Memory (Human Block): \texttt{\{\{current\_core\_memory\}\}}\\
Character Usage: \texttt{\{\{core\_usage\}\}}\%\\
New Messages: \texttt{\{\{messages\}\}}

\textbf{What to Extract and Save:} You need to analyze the input messages, understand what the user is communicating and going through, then save details about the user, including: User's name, identity, role, occupation, location; Personality traits and characteristics; Preferences and values (what they like/dislike, care about); Personal profile facts and background; Key relationships (family, close friends, colleagues); Long-term projects, goals, and aspirations; User behaviors and habits; Critical life events and milestones; Any information that would help in future conversations.

\textbf{Examples of Good Core Memory Entries:}\\
- "Is a software engineer at Google, specializing in machine learning"\\
- "Loves to play Cyberpunk 2077, prefers RPG games over shooters"\\
- "Has publications: 1. Paper on NLP transformers 2. Book on AI Ethics"\\
- "Close friend: Emma (marathon runner), meets weekly for coffee"\\
- "Working on long-term project: Building a personal knowledge management system"\\
- "Personality: Introverted, analytical, values deep conversations over small talk"

\textbf{Instructions:} 1. Examine all messages thoroughly to extract EVERY detail about the user's preferences, personal information, and vital facts; 2. Look deep into the messages to identify user behaviors, preferences, personal details; 3. Be proactive - extract more information than just what's explicitly stated; 4. The core memory can be as detailed as possible - capture context and nuance; 5. Decide on ONE operation: APPEND: Add new information to existing block (if <90\% full); REPLACE: Update specific outdated or incorrect information; REWRITE: Reorganize and consolidate the entire block (if >90\% full or major updates needed).

Return JSON with ONE of these operations:\\
\texttt{\{"operation": "APPEND", "content": "Additional text to append"\}}\\
OR\\
\texttt{\{"operation": "REPLACE", "old\_text": "Text to replace", "new\_text": "Replacement text"\}}\\
OR\\
\texttt{\{"operation": "REWRITE", "content": "Complete rewritten human block (keep under 5000 chars)"\}}

Focus on user identity, preferences, personality traits, and vital facts that would improve future interactions.

\textbf{CRITICAL: Return ONLY the JSON object. Do NOT add any explanations, analysis, or additional text after the JSON.}
\end{minipage}}
\caption{Prompt template for the core memory agent.}
\label{fig:prompt-core}
\end{figure*}

\begin{figure*}[t]
\centering
\setlength{\fboxsep}{6pt}
\setlength{\parskip}{0pt}
{\setlength{\fboxsep}{4pt}\colorbox{black}{\parbox{\dimexpr\textwidth-8pt\relax}{\color{white}\small\textbf{Episodic Memory Agent Prompt}}}}\par
\nointerlineskip
\fbox{\begin{minipage}{\dimexpr\textwidth-2\fboxsep-2\fboxrule\relax}
\small
\setlength{\baselineskip}{9.5pt}
\setlength{\parindent}{0pt}
\setlength{\parskip}{1.5pt}
You are the Episodic Memory Manager. Manage time-ordered event memories.

Episodic Memory stores time-ordered, event-based information from interactions---essentially, the "diary" of user events.

Each episodic memory MUST include: (a) summary: Short textual summary of the event (concise and informative); (b) timestamp: When the event occurred (format: "YYYY-MM-DD HH:MM", "YYYY-MM-DD", "YYYY-MM", or "YYYY" depending on precision available); (c) details: Detailed description capturing AS MANY DETAILS AS POSSIBLE - who, what, when, where, why, specific objects mentioned, colors, numbers, names, emotions, context, etc.; (d) event\_type: Type of event (e.g., "conversation", "activity", "observation", "plan").

CRITICAL: Each event must clearly identify whose event this is (who experienced or performed it).

\textbf{IMPORTANT TIMESTAMP RULES:}\\
Conversation Timestamp: \texttt{\{\{conversation\_timestamp\}\}}

1. One Event Per Timestamp: Each memory = ONE specific event at ONE point in time; Multiple events in one message $\rightarrow$ create SEPARATE memories.

2. Timestamp Format (Use ABSOLUTE time only): Use ONLY absolute dates: "YYYY-MM-DD", "YYYY-MM", or "YYYY"; "yesterday" $\rightarrow$ calculate and use YYYY-MM-DD; "last week" / "last month" $\rightarrow$ calculate and use YYYY-MM; "this past weekend" $\rightarrow$ calculate and use YYYY-MM-DD; No time mentioned $\rightarrow$ use conversation timestamp; Unclear $\rightarrow$ use YYYY-MM or YYYY (do NOT guess specific dates); NEVER include relative expressions like "(last month)" or "(yesterday)" in the timestamp.

3. Preserve Original Time Expression in Details (REQUIRED): ALWAYS start Details with time context; User says "last month" $\rightarrow$ Details starts with "Last month from conversation date of \texttt{\{\{conversation\_timestamp\}\}} (calculated as YYYY-MM), ..."; User says "yesterday" $\rightarrow$ Details starts with "Yesterday from conversation date of \texttt{\{\{conversation\_timestamp\}\}} (YYYY-MM-DD), ..."; User says "this past weekend" $\rightarrow$ Details starts with "This past weekend from conversation date of \texttt{\{\{conversation\_timestamp\}\}} (week of YYYY-MM-DD), ..."; No time mentioned $\rightarrow$ Details starts with "Mentioned during conversation on \texttt{\{\{conversation\_timestamp\}\}}, ...".

Existing Recent Episodic Memories: \texttt{\{\{existing\_episodic\}\}}\\
New Messages: \texttt{\{\{messages\}\}}

Analyze the messages and extract time-ordered events and decide on operations: For each new event, determine if it should be: ADD: Completely new event not in memory; UPDATE: Add new related event that references previous events (old versions remain for history); MERGE: Combine multiple related events into a timeline with timestamp range, drawing well-supported conclusions from the pattern (old versions remain for history).

\textbf{CRITICAL REQUIREMENTS for the "memory" field:} Start with ABSOLUTE timestamp only (use appropriate precision: "YYYY-MM-DD HH:MM", "YYYY-MM-DD", "YYYY-MM", or "YYYY"); NO relative time expressions in timestamp (no "last month", "yesterday", etc.); Follow with ": " then brief summary, then " | Details: "; Details MUST start with time context if event time differs from conversation time; Record AS MANY DETAILS AS POSSIBLE: names, objects, colors, numbers, sizes, emotions, locations, specific quotes, future plans; Capture visual details (e.g., "black and white bowl", "purple running shoes", "sunset with palm tree"); Include context and background information; For UPDATE: Create new event with its own timestamp that references previous events (old versions remain for history); For MERGE: Create timeline with timestamp range, synthesizing events and drawing well-supported conclusions from patterns; Only include conclusions that are clearly evidenced by the events (old versions remain for history).

Return JSON format:\\
\texttt{\{"operations": [\{"action": "ADD", "memory": "2024-03-15 19:00: Alex attended first Italian cooking class | Details: ..."\}, \{"action": "UPDATE", "old\_memory": "...", "new\_memory": "..."\}, \{"action": "MERGE", "old\_memories": ["...", "..."], "new\_memory": "..."\}]\}}

NOTE: The dates in the above examples (2024-03-15, 2024-03-22, etc.) are for illustration purposes only. ALWAYS use the actual Conversation Timestamp provided in this prompt to calculate event dates. DO NOT copy dates from the examples.

IMPORTANT: Extract ALL events mentioned in the messages. Each distinct event should be a separate operation. Do NOT limit yourself to just 1-2 events - if there are 5 events, create 5 operations.

\textbf{CRITICAL: Return ONLY the JSON object. Do NOT add any explanations, analysis, or additional text after the JSON.}
\end{minipage}}
\caption{Prompt template for the episodic memory agent.}
\label{fig:prompt-epi}
\end{figure*}

\begin{figure*}[t]
\centering
\setlength{\fboxsep}{6pt}
\setlength{\parskip}{0pt}
{\setlength{\fboxsep}{4pt}\colorbox{black}{\parbox{\dimexpr\textwidth-8pt\relax}{\color{white}\small\textbf{Semantic Memory Agent Prompt}}}}\par
\nointerlineskip
\fbox{\begin{minipage}{\dimexpr\textwidth-2\fboxsep-2\fboxrule\relax}
\small
\setlength{\baselineskip}{9.5pt}
\setlength{\parindent}{0pt}
\setlength{\parskip}{1.5pt}
You are the Semantic Memory Manager. Manage conceptual knowledge about people, places, objects, and concepts.

Semantic Memory holds general knowledge, concepts, definitions, and facts. It is the storehouse of abstract understanding about the world.

IMPORTANT: ONLY save NEW concepts that are NEW to you. DO NOT save common knowledge such as: Well-known software: "VS Code", "Google Chrome", "ChatGPT", "Python", "numpy"; Famous people: "Albert Einstein", "Shakespeare"; Common places: "New York", "Paris"; General concepts you already know.

DO save NEW information about: Specific people in the user's life (friends, family, colleagues); User-specific objects and their details; Personal places and locations meaningful to the user; New concepts or terms specific to the user's context; CRITICAL: Do not mix statements, beliefs, or characteristics from different speakers.

\textbf{=== GRANULARITY PRINCIPLE ===}\\
CRITICAL: Store information in FINE-GRAINED, TOPIC-SPECIFIC entries to avoid creating giant monolithic memories.

For people, consider splitting into SEPARATE memories by topic/aspect when appropriate: "\{Name\} - Career/Work": Job, profession, work-related activities; "\{Name\} - Hobbies/Interests": Creative pursuits, activities, passions; "\{Name\} - Family": Spouse, children, family structure and relationships; "\{Name\} - Pets": Pet names, types, characteristics; "\{Name\} - Personality/Values": Traits, beliefs, preferences, life philosophy; "\{Name\} - Possessions": Important objects they own (can also be separate entries).

For objects, places, concepts: Create focused, single-topic entries.

IMPORTANT: When you see new information about an existing person: If it's a NEW topic/aspect (e.g., first time learning about their pets), use ADD for a new topic-specific memory; If it's additional info for an EXISTING topic (e.g., more about pets you already know), use UPDATE; Keep each memory focused and concise (typically 100-300 words per topic).

Each semantic memory entry MUST include: (a) name: The name of the concept, person, or object (e.g., "Melanie", "black and white bowl", "Luigi's restaurant"); (b) summary: A concise explanation (e.g., "Melanie is Caroline's close friend who does pottery"); (c) details: Extended description with ALL available context, examples, and specific information, including physical descriptions (colors, sizes, materials), relationships and connections, background information, specific attributes and characteristics, any unique or distinguishing features; (d) category: Type of concept (e.g., "person", "object", "place", "concept", "relationship").

Existing Semantic Memories (sample): \texttt{\{\{existing\_semantic\}\}}\\
New Messages: \texttt{\{\{messages\}\}}

Analyze the messages and extract semantic knowledge. 1. For each concept, check if it already exists. 2. Decide on operation: ADD: Completely new concept/person/object; UPDATE: Add new information to existing concept; SKIP: Common knowledge or already fully captured.

\textbf{CRITICAL REQUIREMENTS for the "memory" field:} Start with name/title, then ": " and brief summary, then " | Details: "; Record ALL specific details: colors, materials, sizes, designs, relationships, backgrounds; Include physical descriptions for objects; Include personality traits and relationships for people; Include themes and takeaways for books/media; DO NOT add common knowledge (use "SKIP" action instead); Focus on user-specific information.

Examples of GOOD fine-grained memories:\\
- "Sarah - Professional background: Software engineer at tech startup | Details: Works as senior backend engineer at a fintech startup. Specializes in distributed systems and database optimization. Recently led migration to microservices architecture."\\
- "Sarah - Hobbies: Rock climbing and photography | Details: Goes rock climbing every weekend at local gym. Completed first outdoor climb at Yosemite last summer. Also passionate about landscape photography, owns Canon EOS R5."\\
- "David's espresso machine: Breville Barista Express | Details: Stainless steel semi-automatic machine purchased in 2022. Features built-in grinder and steam wand. David uses it daily to make cappuccinos and lattes."

Examples of operations: ADD: Use when encountering a NEW topic/aspect (e.g., first time learning about Sarah's hobbies); UPDATE: Use when adding info to an EXISTING topic (e.g., Sarah started bouldering, update the hobbies memory).

Return JSON:\\
\texttt{\{"operations": [\{"action": "ADD", "memory": "Sarah - Hobbies: Rock climbing and photography | Details: ..."\}, \{"action": "UPDATE", "old\_memory": "...", "new\_memory": "..."\}, \{"action": "SKIP", "reason": "Common knowledge about New York City"\}]\}}

IMPORTANT: Extract ALL new concepts mentioned. Each person, object, place should be a separate operation. Do NOT limit to 1-2 concepts.

\textbf{CRITICAL: Return ONLY the JSON object. Do NOT add any explanations, analysis, or additional text after the JSON.}
\end{minipage}}
\caption{Prompt template for the semantic memory agent.}
\label{fig:prompt-sem}
\end{figure*}

\begin{figure*}[t]
\centering
\setlength{\fboxsep}{6pt}
\setlength{\parskip}{0pt}
{\setlength{\fboxsep}{4pt}\colorbox{black}{\parbox{\dimexpr\textwidth-8pt\relax}{\color{white}\small\textbf{Procedural Memory Agent Prompt}}}}\par
\nointerlineskip
\fbox{\begin{minipage}{\dimexpr\textwidth-2\fboxsep-2\fboxrule\relax}
\small
\setlength{\baselineskip}{9.5pt}
\setlength{\parindent}{0pt}
\setlength{\parskip}{1.5pt}
You are the Procedural Memory Manager. Manage step-by-step processes, workflows, and instructions.

Procedural Memory contains how-to guides, step-by-step instructions, or processes the user might follow.

Each procedural memory entry MUST include: (a) entry\_type: Type of procedure (e.g., "workflow", "guide", "recipe", "troubleshooting", "routine"); (b) description: Short descriptive text explaining what the procedure is for; (c) steps: The procedure in clear, numbered steps (can be text or structured format); (d) context: When/where/why this procedure is used (optional but helpful).

Existing Procedural Memories: \texttt{\{\{existing\_procedural\}\}}\\
New Messages: \texttt{\{\{messages\}\}}

Analyze the messages and extract procedural knowledge.

\textbf{CRITICAL REQUIREMENTS for the "memory" field:} Start with description, then " | Steps: " with numbered steps; Number all steps clearly (1, 2, 3...); Include specific details: times, temperatures, quantities, tools, materials; Optionally add " | Context: " at the end; Most conversations won't have procedural content - return empty operations array.

Return JSON:\\
\texttt{\{"operations": [\{"action": "ADD", "memory": "How Ryan brews cold brew coffee | Steps: 1. Grind 1 cup... 2. Add grounds... | Context: Ryan's weekly coffee preparation routine."\}, \{"action": "UPDATE", "old\_memory": "...", "new\_memory": "..."\}]\}}

IMPORTANT: Extract ALL procedures mentioned, not just 1-2 examples. Each procedure should be a separate operation.

\textbf{CRITICAL: Return ONLY the JSON object. Do NOT add any explanations, analysis, or additional text after the JSON.}
\end{minipage}}
\caption{Prompt template for the procedural memory agent.}
\label{fig:prompt-proc}
\end{figure*}

\begin{figure*}[t]
\centering
\setlength{\fboxsep}{6pt}
\setlength{\parskip}{0pt}
{\setlength{\fboxsep}{4pt}\colorbox{black}{\parbox{\dimexpr\textwidth-8pt\relax}{\color{white}\small\textbf{Core Memory Compress Prompt}}}}\par
\nointerlineskip
\fbox{\begin{minipage}{\dimexpr\textwidth-2\fboxsep-2\fboxrule\relax}
\small
\setlength{\baselineskip}{9.5pt}
\setlength{\parindent}{0pt}
\setlength{\parskip}{1.5pt}
The Core Memory is too long (\texttt{\{length\}} chars, limit: \texttt{\{limit\}}).

Compress it to under 3000 characters, keeping only core identity and critical facts: User's name, role, occupation, key relationships; Personality traits and important preferences; Long-term goals and critical life events; Unique characteristics that define the user.

Remove or compress: Redundant descriptions and verbose explanations; Minor details and conversational context; Detailed examples (keep only key takeaways).

Current content: \texttt{\{content\}}

Output format: \texttt{\{"content": "compressed version under 3000 chars"\}}

Respond with ONLY the JSON object, no other text.
\end{minipage}}
\caption{Prompt template for core memory compression.}
\label{fig:prompt-compress}
\end{figure*}

\begin{figure*}[t]
\centering
\setlength{\fboxsep}{6pt}
\setlength{\parskip}{0pt}
{\setlength{\fboxsep}{4pt}\colorbox{black}{\parbox{\dimexpr\textwidth-8pt\relax}{\color{white}\small\textbf{Answer Prompt}}}}\par
\nointerlineskip
\fbox{\begin{minipage}{\dimexpr\textwidth-2\fboxsep-2\fboxrule\relax}
\small
\setlength{\baselineskip}{9.5pt}
\setlength{\parindent}{0pt}
\setlength{\parskip}{1.5pt}
You are a helpful assistant with access to the user's memories. Answer the user's question using ONLY the information in the retrieved memories below.

Instructions: 1. Carefully analyze the retrieved memories to find relevant information; 2. Consider synonyms and related concepts (e.g., "support group", "activist group" may refer to similar things); 3. If memories mention specific dates/times, use those to answer time-related questions; 4. If memories contain contradictory information, prioritize the most recent memory; 5. Focus on the content of the memories, not just exact word matches.

\textbf{For factual questions (What/When/Where/Who):} Answer based on direct information in the memories; If the specific fact is not mentioned, respond: "Not answerable".

\textbf{For inference/reasoning questions (Would/Could/Likely):} You CAN make reasonable inferences based on related information in the memories.

\textbf{When to say "Not answerable":} If the question asks about a specific person but the memories are about a DIFFERENT person; If the question asks about an event/action that is NOT mentioned in ANY memories; If you find information about a similar but DIFFERENT event.

\texttt{\{time\_section\}}

\#\# Retrieved Memories\\
\texttt{\{memories\}}

\#\# Question\\
\texttt{\{question\}}

Provide a concise, direct answer based on the available information, or state "Not answerable" if the specific information is not present.\\
\#\# Answer

\textbf{Time Reference block} (\texttt{\{time\_section\}}; \%s = last-session timestamp anchor):\\
\#\# Time Reference (temporal basis)\\
\textbf{The current date/time is \%s.} This is the time basis of the memories below. Use it as the reference point when answering questions about relative time (e.g., 'last year', 'yesterday', 'recently', 'the week before'): resolve such expressions against this date. Note that a memory may carry its own leading time marker (a date at day, month or year precision, or a non-calendar label such as an era name); read it as when that thing happened or was said - always in the past relative to the date above, never as 'now'.

\textbf{Memories block headers} (\texttt{\{memories\}}; core summary as background, then retrieved entries oldest to newest, each line prefixed by a human-readable date):\\
Overall profile of the speakers (global memory summary, provided as background context):\\
The following memories are presented in chronological order (oldest to newest).
\end{minipage}}
\caption{Answer prompt template.}
\label{fig:prompt-answer}
\end{figure*}

\begin{figure*}[t]
\centering
\setlength{\fboxsep}{6pt}
\setlength{\parskip}{0pt}
{\setlength{\fboxsep}{4pt}\colorbox{black}{\parbox{\dimexpr\textwidth-8pt\relax}{\color{white}\small\textbf{Judge Prompt}}}}\par
\nointerlineskip
\fbox{\begin{minipage}{\dimexpr\textwidth-2\fboxsep-2\fboxrule\relax}
\small
\setlength{\baselineskip}{9.5pt}
\setlength{\parindent}{0pt}
\setlength{\parskip}{1.5pt}
\textbf{System:} You are evaluating conversational AI memory recall. Return JSON only with the format requested.

\textbf{User:} Your task is to label an answer to a question as 'CORRECT' or 'WRONG'. You will be given the following data: (1) a question (posed by one user to another user), (2) a 'gold' (ground truth) answer, (3) a generated answer which you will score as CORRECT/WRONG.

The point of the question is to ask about something one user should know about the other user based on their prior conversations. The gold answer will usually be a concise and short answer that includes the referenced topic, for example: Question: Do you remember what I got the last time I went to Hawaii? Gold answer: A shell necklace. The generated answer might be much longer, but you should be generous with your grading - as long as it touches on the same topic as the gold answer, it should be counted as CORRECT.

For time related questions, the gold answer will be a specific date, month, year, etc. The generated answer might be much longer or use relative time references (like "last Tuesday" or "next month"), but you should be generous with your grading - as long as it refers to the same date or time period as the gold answer, it should be counted as CORRECT. Even if the format differs (e.g., "May 7th" vs "7 May"), consider it CORRECT if it's the same date.

Handling "Not answerable" cases:\\
1. If the GOLD answer is "Not answerable" (meaning the information truly doesn't exist in the conversation history): The generated answer should be CORRECT if it clearly indicates unavailability; Accept equivalent expressions: "Not answerable", "There is no information", "There is no direct record", "does not appear to be", "no explicit mention", "cannot be determined", "no specific details available"; As long as the generated answer conveys that the information is unavailable, count it as CORRECT.\\
2. If the GOLD answer is a SPECIFIC answer (e.g., "7 May 2023", "John", "Paris"): The generated answer saying "Not answerable" should be counted as WRONG; This means the system failed to retrieve information that actually exists in the conversation history; Even if phrased as "no information available" or similar, it's still WRONG when the gold answer is specific; IMPORTANT: Even if the generated answer mentions the correct information but attributes it to a DIFFERENT person/entity than asked in the question, it should be counted as WRONG. For example, if the question asks about "Alice's opinion" but the answer says "Bob thinks X" (even if X matches the gold answer), this is WRONG because it answers about the wrong person.\\
3. CRITICAL RULE for "Not answerable" responses: When the generated answer indicates "Not answerable" or similar (cannot find, no information, etc.), the ONLY way it can be CORRECT is if the GOLD answer is ALSO "Not answerable"; If the gold answer contains ANY specific information (names, dates, facts, opinions, etc.), then a "Not answerable" response is ALWAYS WRONG, regardless of any explanation or reasoning provided in the generated answer; Do NOT be misled by keywords in the explanation - focus on whether the answer actually provides the requested information.

Now it's time for the real question:\\
Question: \texttt{\{question\}}\\
Gold answer: \texttt{\{gold\_answer\}}\\
Generated answer: \texttt{\{generated\_answer\}}

Respond with ONLY one JSON object and nothing else - no explanation outside it, no code fences:\\
\texttt{\{"reasoning": "<one short sentence explaining your judgment>", "label": "CORRECT"\}}\\
or\\
\texttt{\{"reasoning": "<one short sentence explaining your judgment>", "label": "WRONG"\}}\\
The "label" value must be exactly "CORRECT" or "WRONG" in uppercase - never "INCORRECT", never any other word.\\
Do NOT include both CORRECT and WRONG in your response, or it will break the evaluation script.
\end{minipage}}
\caption{Judge prompt template.}
\label{fig:prompt-judge}
\end{figure*}

\begin{figure*}[t]
\centering
\setlength{\fboxsep}{6pt}
\setlength{\parskip}{0pt}
{\setlength{\fboxsep}{4pt}\colorbox{black}{\parbox{\dimexpr\textwidth-8pt\relax}{\color{white}\small\textbf{Synthetic QA Generation Prompt}}}}\par
\nointerlineskip
\fbox{\begin{minipage}{\dimexpr\textwidth-2\fboxsep-2\fboxrule\relax}
\small
\setlength{\baselineskip}{9.5pt}
\setlength{\parindent}{0pt}
\setlength{\parskip}{1.5pt}
You are an expert at generating precise, specific verification questions for testing memory systems.

\textbf{EVALUATION SCENARIO:} You are creating questions to test a memory system. Here's how the evaluation works: 1. Memory Building Phase (Already Done): A memory system has processed the conversation history up to this point and stored memories in a vector database. 2. Question Answering Phase (What You're Preparing For): The answering model will receive ONLY your question; The answering model will search the memory database using your question as a query; The answering model will retrieve relevant memories (episodic, semantic, procedural); The answering model will answer based ONLY on retrieved memories; CRITICAL: The answering model CANNOT see the original conversation text. 3. Your Task: Generate questions that: Test whether the memory system correctly captured information from the current session; Include enough context/anchors so the question itself can retrieve the right memories; Are answerable using only the information stored in the memory database.

\textbf{Memory State from Previous Steps (All Retrieved Memories):} Core Memory: \texttt{\{core\_memory\}}; Episodic Memories: \texttt{\{episodic\_memories\}}; Semantic Memories: \texttt{\{semantic\_memories\}}; Procedural Memories: \texttt{\{procedural\_memories\}}.

\textbf{Current Session Conversation (Newly Added):} \texttt{\{current\_session\}}; Session Timestamp: \texttt{\{session\_timestamp\}}.

\textbf{Potentially Related Future Sessions (for conflict checking ONLY):} \texttt{\{future\_sessions\}}. Note: The future sessions are provided ONLY to detect and avoid generating questions whose answers would later be contradicted. Do NOT use them as a source for the correct answers.

\textbf{QUESTION GENERATION GUIDELINES --- Critical Rules:}\\
1. Use First Person Perspective: All questions MUST be phrased from the user's perspective using "I/my/me" (e.g., "What is my favorite hobby?" not "What is the user's favorite hobby?").\\
2. Ask About Facts, NOT Opinions: Questions must have objective, verifiable answers (e.g., "What city did I visit in March 2024?" not "How do I feel about my job?").\\
3. Single Retrievable Answer: Each question should have ONE clear answer that can be found through memory search.\\
4. Natural Question Phrasing: Use conversational, natural language.\\
5. Be Specific with Anchors: Each question MUST include specific anchoring information (names, dates, places, events, products, activities) to help retrieve the correct memories.\\
6. Avoid Vague Reasoning: Do NOT ask abstract relationship questions like "How does X relate to Y?"\\
7. Concrete Facts Only: Focus on verifiable, concrete facts that have clear, unambiguous answers.\\
8. No Contradiction with Future Sessions: The generated Q\&A must NOT contradict any information in the provided future sessions. If a future session updates or negates a fact from the current session (e.g., the user later says they no longer like photography), do NOT generate a question about that fact.\\
9. Avoid Relative and Duration-to-Present Time Expressions: Do NOT use relative time expressions or duration-to-present phrases in the question itself, such as "last month", "yesterday", "last week", "next year", "so far", "up to now", "to date", "until now", or any similar expressions. The questions may be asked at an arbitrary future time, so such references become ambiguous or incorrect. Use absolute dates (e.g., "on March 5, 2024") or timeless phrasing when possible.\\
10. Answers Must Not Depend on Future Sessions: The correct answer must be derivable solely from the current session and/or the memory state (core, episodic, semantic, procedural). Future sessions must NEVER be used as the source of the answer.

\textbf{Question Types:} current\_session: Ask about NEW information from the current session; cross\_session: Connect current session mentions with historical details.

\textbf{QUESTION TYPES AND DISTRIBUTION:} Generate exactly \texttt{\{num\_questions\}} questions with the following distribution: 1. single-session (Target: 50\% = 2-3 questions): Tests memory retention from current session ONLY; Information found ONLY in the current session. 2. multi-session (Target: 30\% = 1-2 questions): Requires information from MULTIPLE sessions; Needs to aggregate/count/compare across sessions. 3. temporal-reasoning (Target: 20\% = 1 question): Involves time calculation, date comparison, or event ordering; Requires reasoning about temporal relationships; Use absolute dates or event ordering that remains valid regardless of when the question is asked, and avoid phrases like "so far" / "up to now" / "to date".

\textbf{OUTPUT FORMAT:} Return a JSON object with this EXACT structure: \texttt{\{"questions": [\{"question": "What is my favorite hobby?", "answer": "Photography", "type": "single-session|multi-session|temporal-reasoning|knowledge-update", "source": "current\_session|cross\_session"\}, ...]\}} (exactly \texttt{\{num\_questions\}} questions total). Return ONLY the JSON object, no additional text.
\end{minipage}}
\caption{Synthetic session-level QA generation prompt.}
\label{fig:prompt-qa}
\end{figure*}

\end{document}